%% file: main.tex
\pdfoutput=1

\documentclass[11pt]{article}

\usepackage[preprint]{acl}
\usepackage{times}
\usepackage{latexsym}
\usepackage{makecell}
\usepackage{tabularx}
\usepackage{tcolorbox}
\usepackage{paralist}
\usepackage{fontawesome5}
\usepackage{amsmath}
\usepackage{amssymb}
\usepackage{enumitem}
\usepackage{xspace}
\usepackage[T1]{fontenc}
\usepackage{tikz}
\usetikzlibrary{arrows.meta} 

\newcommand{\agentname}{\textsc{\textbf{\textsf{ControlFreak}}}\xspace}

\newtcolorbox{Summary}{
    colback=gray!10,
    colframe=black,
    boxrule=0.5pt,
    arc=4pt,
    auto outer arc,
    left=4pt,
    right=4pt,
    top=2pt,
    bottom=2pt,
    boxsep=2pt,
    before skip=10pt,
    after skip=0pt,
    fonttitle=\bfseries
}

\usepackage[T1]{fontenc}

\usepackage[utf8]{inputenc}

\usepackage{microtype}

\usepackage{inconsolata}

\usepackage{graphicx}

\usepackage{booktabs}
\usepackage{amsmath}
\usepackage{amssymb}
\usepackage{bbm}
\usepackage{paralist} 
\usepackage{multicol}
\usepackage{multirow}
\usepackage{subcaption}
\usepackage{rotating} 
\usepackage{xurl}
\usepackage{hyperref}
\usepackage{footmisc}
\usepackage{array}
\usepackage{listings}

\lstdefinestyle{prompt}{
    basicstyle=\ttfamily\scriptsize,
    columns=fullflexible,
    keepspaces=true,
    breaklines=true,
    breakatwhitespace=false,
    breakindent=0pt,
    postbreak=\mbox{\textcolor{gray}{$\hookrightarrow$}\space},
    showstringspaces=false,
    frame=single,
    rulecolor=\color{gray!60},
    backgroundcolor=\color{gray!6},
    xleftmargin=2pt,
    xrightmargin=2pt,
    aboveskip=6pt,
    belowskip=6pt
}

\newlength{\famwidth}
\newcommand{\famsrc}[2]{\parbox[t]{\famwidth}{\raggedright\methodfamily{#1}\\[1pt]{\scriptsize #2}}}

\usepackage{xcolor}
\definecolor{ctbg}{HTML}{F7E7BF}   
\definecolor{rkbg}{HTML}{F3DCE8}   
\definecolor{mfbg}{HTML}{C5D5EC}   
\definecolor{clbg}{HTML}{CDEBDF}   
\definecolor{ctfg}{HTML}{8C6A00}   
\definecolor{rkfg}{HTML}{B0487F}   
\definecolor{mffg}{HTML}{1B3F7A}   
\definecolor{clfg}{HTML}{007A58}   
\DeclareRobustCommand{\hlterm}[2]{%
  \texorpdfstring{{\setlength{\fboxsep}{1pt}\colorbox{#1}{\vphantom{Ay}#2}}}{#2}}
\DeclareRobustCommand{\ct}[1]{\hlterm{ctbg}{#1}}
\DeclareRobustCommand{\rk}[1]{\hlterm{rkbg}{#1}}
\DeclareRobustCommand{\mf}[1]{\hlterm{mfbg}{#1}}
\DeclareRobustCommand{\cl}[1]{\hlterm{clbg}{#1}}

\newcommand{\inlinecomment}[1]{}

\newcommand{\repo}[1]{\href{https://github.com/darpanaswal/ControlFreak/tree/main/#1}{\nolinkurl{github.com/darpanaswal/ControlFreak/#1}}}
\DeclareRobustCommand{\risk}[1]{\textcolor{rkfg}{\texttt{#1}}}
\DeclareRobustCommand{\claimtype}[1]{\textcolor{ctfg}{\texttt{#1}}}
\DeclareRobustCommand{\methodfamily}[1]{\textcolor{mffg}{\texttt{#1}}}

\usepackage{calc}
\usepackage{ragged2e}
\newlist{termlist}{description}{1}
\setlist[termlist]{font=\normalfont, labelindent=0pt, labelsep=0.6em,
  leftmargin=!, align=left, before=\RaggedRight, itemsep=1.5pt, parsep=0pt, topsep=4pt, partopsep=0pt}

\newlist{stagelist}{description}{1}
\setlist[stagelist]{font=\normalfont\bfseries\mbox, style=unboxed, before=\RaggedRight, labelindent=0pt, leftmargin=1em,
  labelsep=0.35em, itemsep=2pt, parsep=0pt, topsep=2pt, partopsep=0pt}
\newlist{risklist}{description}{1}
\setlist[risklist]{font=\normalfont, labelindent=-1em, labelwidth=\widthof{\texttt{measurement}}, labelsep=0.5em,
  leftmargin=!, align=left, before=\RaggedRight, itemsep=1pt, parsep=0pt, topsep=2pt, partopsep=0pt}

\input{__macros}

\title{Is AI Interpretability Out of Control?\\[1ex] Mapping and Auditing Methodological Risks
\small \textit{}
}

\author{
  \textbf{Darpan Aswal$^1$}\thanks{Equal contribution.} \quad \textbf{Maxime Méloux$^1$}\footnotemark[1] \quad \textbf{Flora Helmers$^1$} \quad \textbf{Yongxin Zhou$^1$} \quad \textbf{Xinhao Zhang$^1$} \\
  \textbf{Giada Dirupo$^2$} \quad \textbf{François Portet$^1$} \quad \textbf{Chuyuan Li$^1$}\thanks{Equal advising.} \quad \textbf{Maxime Peyrard$^1$}\footnotemark[2] \\
  $^1$Universit\'e Grenoble Alpes, CNRS, Grenoble INP, LIG \quad $^2$Icahn School of Medicine at Mount Sinai \\
  \texttt{darpan.aswal@univ-grenoble-alpes.fr} \\
\makebox[\linewidth][c]{%
    \small
    \begin{tabular}{@{}c@{\hspace{3em}}c@{}}
      Code: \faGithub ~ \href{https://github.com/darpanaswal/ControlFreak}{darpanaswal/ControlFreak}
    \end{tabular}%
  }
}

\begin{document}
\maketitle

\input{latex/abstract}
\input{latex/introduction}
\input{latex/background}
\input{latex/taxonomy}

\input{latex/agent}
\input{latex/nlp_analysis}
\input{latex/related_work}
\input{latex/discussion}
\input{latex/limitations}

\clearpage
\bibliography{references}

\appendix
\input{latex/appendix/taxonomy}
\input{latex/appendix/implementation_details}
\input{latex/appendix/extended_analyses}
\clearpage

\end{document}

%% file: __macros.tex
\usepackage[textsize=tiny]{todonotes}

%% file: latex/abstract.tex
\begin{abstract}
AI interpretability
has a false-positive problem: its methods can yield convincing explanations even for untrained networks. 
While recent work has documented many such failures and the controls that catch them, it remains unclear whether these best practices have been adopted in making interpretability claims more statistically rigorous. 
To address this, we organize this knowledge into an expert-curated taxonomy of claim types, method families and risks in interpretability research, paired with a growing library of published findings recommending family- and claim-specific controls to help address these risks.
Building on this, we introduce \agentname, an LLM pipeline that extracts a paper's empirical claims, identifies risks that could undermine them, and recommends missing controls, grounding each recommendation in supported findings.
Applied to 1{,}993 interpretability papers from eight major ML and NLP venues (2024--2026), \agentname detects that 59\% of papers are potentially missing at least one control whose outcome could challenge a central claim.
\end{abstract}

%% file: latex/introduction.tex
\section{Introduction}
\label{sec:introduction}

AI interpretability aims to develop a scientific understanding of complex AI systems. Central to this ambition is the ability to establish reliable empirical discoveries about their behavior and inner workings. Yet, as recently documented by \newcite{meloux2026the}, interpretability methods are prone to false-positive discoveries, yielding seemingly meaningful but invalid explanations.
For instance, saliency maps can remain plausible after model randomization~\cite{adebayo2018sanity}, probes and sparse autoencoders can uncover seemingly meaningful structures in untrained networks~\cite{conneau-etal-2018-cram,heap2026automated}, and even causal analyses can yield misleading explanations~\cite{makelov2024subspace,melouxeverything,sutter2026non}. Beyond documenting such phenomena, a growing body of work investigates their methodological origins, including the conflation of information encoding with information use~\cite{ravichander-etal-2021-probing,elazar-etal-2021-amnesic}, the instability of explanations~\cite{Ghorbani_Abid_Zou_2019,dombrowski2019explanations,piratla2024estimationconceptexplanationsuncertainty}, the sensitivity of causal analyses to experimental design~\cite{zhang2024towards,meloux2026mechanistic}, and the effects of redundant computational pathways~\cite{mcgrath2023hydraeffectemergentselfrepair}.
How can we build on these individual methodological advances to establish more systematic safeguards against false discovery?


\begin{figure}[t]
\centering
\includegraphics[width=0.9\columnwidth]{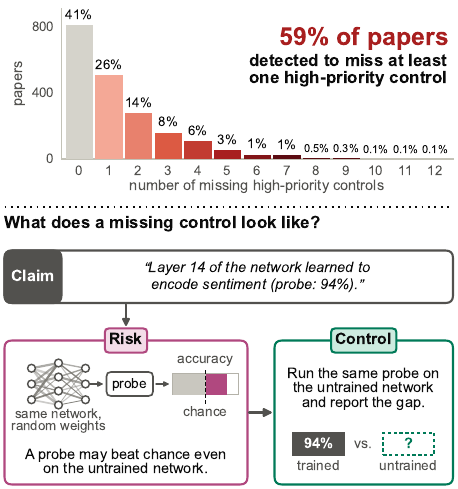}
\caption{Distribution of papers potentially missing high-priority controls detected by \agentname across 1{,}993 interpretability papers (top), with an example linking a claim to its methodological risk and missing control (bottom).}
\label{fig:overview}
\end{figure}

A promising starting point is to view AI interpretability as a statistical--causal inference problem~\cite{pmlr-v202-senetaire23a,meloux2026the,joshi2026causalitykeyinterpretabilityclaims}: researchers collect computational traces, possibly under interventions, to infer properties of computational systems and test hypotheses about them.
Methodological risks can then be understood as potential failures at different stages of this inference process.
While some are classical threats to statistical and causal inference, for which well-established safeguards exist, the failure modes discussed above illustrate the need for additional, interpretability-specific safeguards, such as model randomization tests, probing control tasks, intervention-based validation, and specialized statistical hypothesis tests~\cite{adebayo2018sanity,hewitt-liang-2019-designing,elazar-etal-2021-amnesic,shi2024hypothesistestingcircuithypothesis,meloux2026the}.
Unlike established statistical methodology, this specialized body of knowledge is still evolving and remains scattered across the literature.
Moreover, its applicability is fundamentally claim-dependent: a probing experiment may provide adequate evidence that information is encoded in a representation, but insufficient evidence that the model uses this information.
Identifying relevant risks and controls therefore requires reasoning jointly about the scientific claim and the method used to support it.
We argue that this perspective provides a principled basis for organizing methodological knowledge around the relationships between scientific claims, interpretability methods, risks, and experimental controls.

Organizing this knowledge is, however, only a first step towards improving research practices.
Researchers must still identify which documented risks apply to their claims and adapt the recommended controls to their experimental setups, an increasingly demanding task as the methodological literature grows.
This presents an opportunity for AI-assisted methodological auditing.
While recent efforts have explored the use of LLMs and agents for code implementation, experimentation, manuscript writing~\cite{lu2026towards,schmidgall-etal-2025-agent,weng2025cycleresearcher}, and peer review~\cite{gao2024reviewer2,idahl2025openreviewer,d2024marg,jin2024agentreview,gao2025reviewagents}, a complementary objective is to assist researchers in establishing the empirical validity of their claims.
Rather than delegating scientific judgment to LLMs, we propose leveraging their ability to match documented risks to scientific claims and adapt recommended controls to specific experimental setups, grounding their analysis in methodological knowledge curated by human experts.
Such assistance could both help researchers anticipate and mitigate risks when designing experiments and enable systematic investigations of the extent to which known methodological risks are addressed in existing research.

Specifically, in this work, we take three steps towards these objectives, each constituting a distinct contribution:
\textbf{(i) Organizing methodological knowledge.}
We introduce an expert-curated taxonomy of \ct{claim types}, \mf{method families}, \rk{risks}, and associated \cl{controls}, grounded in the statistical--causal perspective and synthesizing methodological findings from the interpretability literature. The taxonomy is designed to evolve as new methodological research emerges.
\textbf{(ii) Making methodological knowledge actionable.}
We introduce \agentname{}, an LLM pipeline for auditing empirical claims in AI interpretability research.
Given a research paper or experimental protocol, \agentname{} identifies claims and their supporting methods, assesses applicable risks and their severity, and recommends missing controls.
Its analysis is grounded in the expert-curated taxonomy, leveraging LLMs to match documented risks to claims and adapt recommended controls to specific experimental setups, with explicit references to the supporting methodological literature.
\textbf{(iii) Characterizing current research practices.}
We conduct a large-scale audit of approximately 2,000 recent interpretability papers published at major ML and NLP conferences, examining the prevalence and distribution of unaddressed methodological risks across claim types and method families. We find that 59\% of papers potentially lack at least one high-priority control, i.e., a control whose outcome could falsify a central claim (see Figure~\ref{fig:overview}).

%% file: latex/background.tex
\begin{figure*}[t]
\centering
\resizebox{\textwidth}{!}{%
\begin{tikzpicture}[
    font=\sffamily\footnotesize,
    node/.style={draw=black!55, fill=black!4, rounded corners=2pt, align=center,
                 inner sep=4pt, minimum height=1.1cm},
    edge/.style={-{Stealth[length=2.2mm]}, thick, black!65},
    stack/.style={anchor=south, align=center, inner sep=0pt, font=\sffamily\scriptsize},
    understack/.style={anchor=north, align=center, inner sep=0pt, font=\sffamily\scriptsize},
]
\newcommand{\mfchip}[1]{\textcolor{mffg}{\strut #1}}
\newcommand{\ctchip}[1]{\textcolor{ctfg}{\strut #1}}
\newcommand{\rkchip}[1]{\textcolor{rkfg}{\strut #1}}
\newcommand{\riskstack}[2]{\node[stack] at ([yshift=2pt]#1) {#2};}
\newcommand{\riskstackunder}[2]{\node[understack] at ([yshift=-2pt]#1) {#2};}

\def\xT{0}\def\xS{3.7}\def\xQ{8.1}\def\xE{12.8}\def\xC{18.0}
\node[node, minimum width=1.9cm] (T) at (\xT,0) {\textbf{Task}\\$(\mu,\mathcal{E},D)$};
\node[node, minimum width=1.9cm] (S) at (\xS,0) {\textbf{System}\\$(f,P_U)$};
\node[node, minimum width=1.9cm] (Q) at (\xQ,0) {\textbf{Query--trace}\\\textbf{pairs} $T_n$};
\node[node, text width=2.2cm] (E) at (\xE,0) {%
    \textbf{Explanation} $\hat e$\\[1pt]
    {\scriptsize\mf{method families}}\\[2pt]
    \scriptsize
    \mfchip{input attribution},\\
    \mfchip{circuits},\\
    \mfchip{probing},\\
    \textcolor{mffg}{\dots}};
\node[node, text width=2.9cm] (C) at (\xC,0) {%
    \textbf{Claim}\\[1pt]
    {\scriptsize\ct{claim types}}\\[2pt]
    \scriptsize
    \ctchip{explanation fits},\\
    \ctchip{explanation is unique},\\
    \ctchip{absence of effect},\\
    \ctchip{causal effect},\\
    \ctchip{explanation generalizes},\\
    \ctchip{stronger explanation},\\
    \ctchip{matches human concept}};

\draw[edge] (T) -- (S);
\draw[edge] (S) -- (Q);
\draw[edge] (Q) -- (E);
\draw[edge] (E) -- (C);

\node[stack] (ip) at ([yshift=2pt]T.north) {\rkchip{task not}\\[-1pt]\rkchip{well defined}};
\riskstack{S.north}{\rkchip{confounding}\\[-1pt]\rkchip{variables}}
\riskstackunder{S.south}{\rkchip{effect independent}\\[-1pt]\rkchip{of system}}
\riskstack{Q.north}{\rkchip{(implementation}\\[-1pt]\rkchip{errors)}}
\riskstack{5.9,0}{\rkchip{effect produced}\\[-1pt]\rkchip{by method}}

\riskstack{10.35,0}{\rkchip{metric not}\\[-1pt]\rkchip{adapted to claim},\\[1pt]\rkchip{effect produced}\\[-1pt]\rkchip{by method},}
\riskstackunder{10.35,0}{\rkchip{other explanations}\\[-1pt]\rkchip{exist},\\[1pt]\rkchip{selection or}\\[-1pt]\rkchip{baseline bias},\\[1pt]\rkchip{effect is noise}}

\riskstack{15.2,0}{\rkchip{metric not}\\[-1pt]\rkchip{adapted to claim},}
\riskstackunder{15.2,0}{\rkchip{causal level}\\[-1pt]\rkchip{mismatch},\\[1pt]\rkchip{unsupported}\\[-1pt]\rkchip{generalization}}

\node[anchor=base east, font=\sffamily\footnotesize\bfseries] at ([xshift=-6pt]T.west |- ip.base) {\rk{Risks}};
\end{tikzpicture}}
\caption{\textbf{Overview of the taxonomy.} In the inference chain of \S\ref{sec:background}, we place \rk{risks} on the node or edge where they arise. Each \rk{risk} except \risk{task not well defined} comes with a general \cl{control} (Table~\ref{tab:taxonomy_risks}). \mf{Method families} classify the explanation $\hat e$ by its hypothesis class $\mathcal{E}$, and \ct{claim types} classify what the claim asserts about it.}
\label{fig:taxonomy_overview}
\end{figure*}
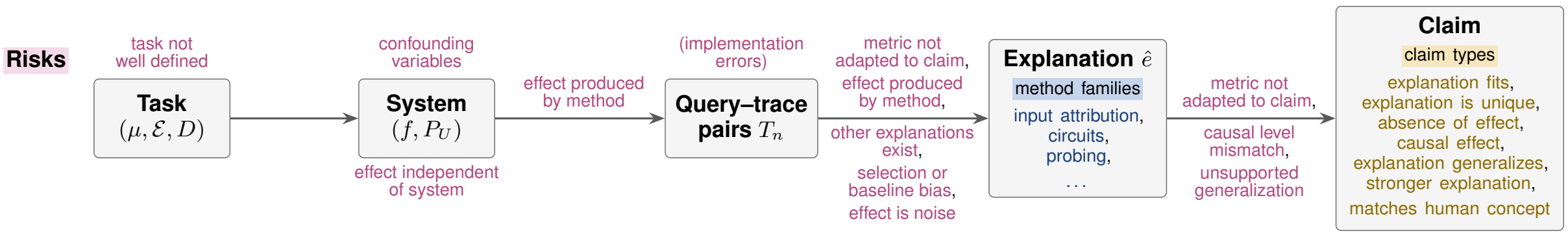

\section{Background}
\label{sec:background}
We adopt the statistical--causal perspective on AI interpretability introduced by~\citet{meloux2026the}, in which explanations are seen as simpler models or surrogates that summarize aspects of a complex computational system.
A computational system $f$ together with an input distribution $P_{\mathbf{U}}$ representing the behavior of interest defines a Structural Causal Model (SCM) $\mathfrak{C} := (f, P_{\mathbf{U}})$.
By sampling inputs and running the system, possibly under interventions, researchers collect computational traces (e.g., inputs, activations, and outputs of an LLM) from which they seek to infer explanations.
An interpretability task is then characterized by three ingredients $(\mu, \mathcal{E}, D)$: (1)~a distribution $\mu$ over observational or interventional queries about $\mathfrak{C}$, specifying what we aim to explain and which causal questions should be answered; 
(2)~a hypothesis space $\mathcal{E}$, specifying what form the explanation can take; 
and (3)~a discrepancy measure $D$, specifying how well an explanation answers these queries.

A good explanation minimizes the expected discrepancy $L_\mu$ between its predictions and the answers provided by the system:
\begin{equation}
\begin{aligned}
    e^* &\in \arg\min_{e \in \mathcal{E}} L_\mu(e), \\
    \text{where } L_\mu(e) 
    &= \mathbb{E}_{q \sim \mu}
    \left[D(q(\mathfrak{C}), S_e(q))\right].
\end{aligned}
\end{equation}
Here, $L_\mu(e)$ denotes the population risk of $e$ and $S_e(q)$ denotes the answer predicted by explanation $e$ to query $q$.
This framework accommodates diverse forms of computational explanations, from behavioral descriptions and feature attribution to probes, circuits, and causal abstractions, through different choices of $(\mu, \mathcal{E}, D)$.


\paragraph{The inference pipeline.}
In practice, researchers specify an interpretability task, select a system to study, and collect a finite set of query--trace pairs $\mathcal{T}_n$ by running the system, possibly under interventions.
An interpretability method $M$ then acts as a statistical estimator, producing an explanation $\hat e = M(\mathcal{T}_n)$, often by minimizing an empirical estimate $\hat L_\mu$ of the population risk $L_\mu$.
Researchers use the resulting explanation and its empirical evaluation to formulate scientific claims.
We summarize this process as the following inference pipeline:
\begin{equation}
\begin{aligned}
\underbrace{(\mu,\mathcal{E},D)}_{\text{task}}
    &\to \underbrace{\mathfrak{C}=(f,P_{\mathbf{U}})}_{\text{system}}
    \to \underbrace{\mathcal{T}_n}_{\text{query--trace pairs}}\\
    &\xrightarrow{\;M\;}
    \underbrace{\hat e}_{\text{explanation}}
    \to \underbrace{\text{claim}}_{\text{scientific conclusion}}.
\end{aligned}\label{eq:pipeline}
\end{equation}
The validity of a claim depends on the adequacy of the entire inference pipeline, from the specification of the task and the collection of computational traces to the estimation of an explanation and the conclusions drawn from it.
This pipeline provides the foundation for our taxonomy of interpretability methods, scientific claims, methodological risks, and experimental controls.
We elaborate on each of these components in turn.


%% file: latex/taxonomy.tex
\section{A Taxonomy for Method Families, Claim Types and Risks in Interpretability Research}
\label{sec:taxonomy}

Figure~\ref{fig:taxonomy_overview} summarizes our taxonomy at a high level. It contains four main concepts: \mf{method families}, \ct{claim types}, \rk{risks} and \cl{controls}.

\subsection{\mf{Method Families}}
We organize interpretability methods primarily by their hypothesis class $\mathcal{E}$, since it reflects a method's main commitment: the type of explanation it produces. Examples include importance scores over elements, simplified computational models, mappings from activations to variables, textual explanations, structures in activation space, summary statistics, and sets of inputs.

This initial classification yields broad groups, whose level of granularity does not always match the distinctions made within the interpretability community. For example, circuits and symbolic regression both explain a model in terms of a simpler mechanism, yet largely distinct communities study these. To better reflect such distinctions, we 
subdivide these groups into \mf {method families}, drawing on existing surveys such as \citet{ferrando2024primerinnerworkingstransformerbased} and \citet{molnar2025}.  
For each family, we further specify its more narrowly defined surrogate class, the queries typically used, and the corresponding evaluation discrepancies. We also characterize each family's queries by their position in Pearl's causal hierarchy (the \textit{rung} at which they operate; \citealp{Pearl_2009}): observational, interventional, or counterfactual (specific alternatives). This distinction matters because explanations found at a lower level do not, in general, determine explanations at a higher one \cite{pearl_cht}. Each level therefore entails different risks.

Resulting \mf{method families} with their group, surrogate class, query rung, example methods and matching surveys are in Tables~\ref{tab:taxonomy_families} and~\ref{tab:taxonomy_families_2} (\S~\ref{app:taxonomy}).

\subsection{\ct{Claim Types}}
While method families characterize the type of explanation produced, \ct{claim types} characterize what is asserted about explanations and their relationship to the underlying computational system.
Building on the statistical--causal framework, we distinguish them by the aspect of the interpretability task they concern: quantification over $\mathcal{E}$, i.e., the existence of explanations satisfying a given criterion (\claimtype{explanation fits}, \claimtype{explanation is unique}, \claimtype{absence of effect}); the causal rung of $\mu$ (\claimtype{causal effect}) and its scope (\claimtype{explanation generalizes}); the comparison of population risks (\claimtype{stronger explanation}); and the semantic interpretation of $\mathcal{E}$ (\claimtype{matches human concept}).
A claim of each type asserts that:

\newcommand{\termlabel}[1]{\normalfont\smash[b]{\parbox[t]{\labelwidth}{\RaggedRight\hyphenpenalty=10000 #1}}}
{\small
\begin{termlist}[labelwidth=\widthof{\texttt{explanation:}}, leftmargin=!, labelsep=0.5em,
  format=\termlabel]
    \item[\claimtype{explanation fits}:] at least one explanation $e \in \mathcal{E}$ has a \textit{good fit} (e.g., $L_\mu(e) \leq \varepsilon$);
    \item[\claimtype{explanation is unique}:] exactly one explanation fits, up to task-relevant symmetries;
    \item[\claimtype{absence of effect}:] no explanation within a target subset of $\mathcal{E}$ fits, or an effect of interest is negligible;
    \item[\claimtype{causal effect}:] an explanation $\hat e$ accurately answers interventional or counterfactual queries, rather than merely capturing observational relationships;
    \item[\claimtype{explanation generalizes}:] $\hat e$ remains valid under a different or broader query distribution $\mu'$ (e.g., new inputs, tasks, or models);
    \item[\claimtype{stronger explanation}:] one explanation achieves lower risk than another, $L_\mu(\hat e_1) < L_\mu(\hat e_2)$, possibly across methods, models, or experimental settings;
    \item[\claimtype{matches human concept}:] an explanation is correctly associated with a human-interpretable concept (e.g., a direction in activation space represents a particular semantic concept).
\end{termlist}}

We separate \claimtype{absence of effect} from \claimtype{explanation fits} because establishing absence requires different evidence from failing to prove existence~\cite{popp-logi,lakens_2017}. \claimtype{explanation generalizes} and \claimtype{matches human concept} claims concern external~\cite{transportability} and construct validity~\cite{cronbach_construct_1955} of explanations respectively.

These types are not mutually exclusive: a single scientific claim may combine several assertions.
For example, \textit{``this is the circuit responsible for IOI''} may simultaneously constitute an \claimtype{explanation fits} (\textit{``this is$\dots$ for''}), an \claimtype{explanation is unique} (\textit{``the''}), and a \claimtype{causal effect} (\textit{``responsible for''}) claim.
Distinguishing these assertions matters because each entails different methodological risks and empirical safeguards.

Table~\ref{tab:claim_crosswalk} (\S~\ref{app:taxonomy}) situates these types within established frameworks for classifying claims and hypotheses, covering logical form \citep{popp-logi}, position in Pearl's causal hierarchy \citep{pearl_cht}, required statistical test design \citep{ich_1998,lakens_2017}, underlying validity type \citep{shadish2002experimental}, and susceptibility to canonical errors \citep{mayo_error_1996}.

\subsection{\rk{Risks} and \cl{Controls}}

According to Mayo's notion of \textit{severe testing}, a result provides strong evidence for a hypothesis $H$ only if the testing procedure would likely have detected a falsification of $H$ had one been present~\citep{mayo_error_1996}.
To assess a claim, we must therefore ask under which other hypotheses the same result would have been obtained. We define a \rk{\textbf{risk}} as a potential failure of inference that threatens the validity of a claim, and a \cl{\textbf{control}} as an experiment or analysis designed to detect or rule out such a failure. The inference pipeline 
introduced in \S~\ref{sec:background} 
provides a systematic way to organize these risks.
We distinguish risks associated with the specification or validity of the objects at each node from those arising in the inferential steps connecting them, i.e., edges.

\subsubsection*{Node-level risks}

\noindent\textbf{Task.} The interpretability task $(\mu, \mathcal{E}, D)$ may be insufficiently specified (\risk{task not well defined}), making it unclear what evidence would establish the claim. A well-defined task is a precondition for identifying appropriate controls.

\noindent\textbf{System.} The observed result may arise from properties of the system other than those invoked by the claim. For AI interpretability, we consider risks that arise from the architecture and input statistics alone (\risk{effect independent of system}), or from a confounding input variable (\risk{confounding variables}).

\noindent\textbf{Query-trace pairs.} The collected traces may be incorrect, for example due to implementation errors. We exclude this source of risk from our taxonomy, as such errors are generally difficult to identify from a research paper alone.

\subsubsection*{Edge-level risks}

\noindent\textbf{System $\to$ traces.} The trace collection procedure may itself induce the observed effect, for example through off-distribution interventions (\risk{effect produced by method}).

\noindent\textbf{Traces $\to$ explanation.} The inference of an explanation from computational traces is subject to several sources of error:
\begin{compactitem}
    \item \textit{Sampling variability.} The empirical risk $\hat{L}_{\mu}$ may deviate from the population risk $L_{\mu}$ due to finite samples of queries, inputs, or random seeds (\risk{effect is noise}).
    \item \textit{Estimation procedure.} The method may introduce effects of its own, for example through probe capacity or training objectives (\risk{effect produced by method}), or the discrepancy $D$ may inadequately capture the property of interest (\risk{metric not adapted to claim}).
    \item \textit{Selection and evaluation.} The reported explanation or experimental setting may have been selected based on observed results, or evaluated against inadequate baselines (\risk{selection or baseline bias}).
    \item \textit{Identifiability.} Multiple explanations may achieve the same population risk, preventing the identification of a particular explanation from the available evidence (\risk{other explanations exist}).
\end{compactitem}

\noindent\textbf{Explanation $\to$ claim.} The claim may exceed what the inferred explanation and its evaluation establish, by generalizing beyond the evaluated query distribution (\risk{unsupported generalization}), asserting a higher causal rung than the evidence supports (\risk{causal level mismatch}), or assigning a semantic interpretation that the discrepancy $D$ does not capture (\risk{metric not adapted to claim}).

Except for \risk{task not well defined}, which is a precondition for empirical validation, we associate each retained risk with a general \cl{control}.
Table~\ref{tab:taxonomy_risks} summarizes these risks, their associated controls, and the \ct{claim types} to which they may apply.

\subsection{Design and Grounding}

The taxonomy draws on established methodological frameworks at each level. Our \mf{method families} build on classifications from existing interpretability surveys (Tables~\ref{tab:taxonomy_families} and~\ref{tab:taxonomy_families_2}), adapted to the statistical--causal framework of~\citet{meloux2026the}, while our \ct{claim types} draw on established classifications of empirical claims (Table~\ref{tab:claim_crosswalk}).
We further relate our \rk{risks} to four methodological frameworks: sources of total survey error~\citep{groves_survey_2011}, threats to experimental validity~\citep{shadish2002experimental}, Mayo's canonical errors~\citep{mayo_error_1996}, and defeaters in defeasible reasoning~\citep{pollock_defeasible_1987,prakken_abstract_2010} (see details in Table~\ref{tab:risk_crosswalk}, \S\ref{app:taxonomy}).
Seven of our ten risks have counterparts in established error and validity frameworks, while three reflect challenges particularly relevant to the study of computational mechanisms (\risk{effect independent of system}, \risk{other explanations exist}, and \risk{causal level mismatch}).
Direct access to the mechanisms of artificial neural networks provides opportunities to design specific controls for these risks.

The taxonomy does not aim to be, and cannot be, an exhaustive list of all possible risks. Instead, it should represent the important documented ones in the field. We do find empirical indications of the taxonomy's coverage: 
all 67 risk sources in our library, drawn from 27 papers, map onto at least one \rk{risk}, with 55 mapping onto exactly one.
Across our corpus (\S\ref{sec:nlp_analysis}), the extractor fails to assign a valid \ct{claim type} to only 0.1\% of empirical claims, while fewer than 0.1\% involve methods that the extractor cannot assign to an existing \mf{method family} (Figure~\ref{fig:failure_analysis}). Although these observations do not establish the completeness of the taxonomy or the correctness of individual assignments, they suggest that it accommodates a broad range of documented methodological problems and contemporary interpretability practices. We maintain a human-curated collection of \emph{risk sources}, i.e., papers that document methodological risks, empirically or theoretically demonstrate their consequences, and propose relevant controls.
This collection is designed to grow with new methodological research, allowing the taxonomy to evolve alongside the field. We discuss its scope and limitations in \S\ref{sec:discussion}.

%% file: latex/agent.tex
\section{\agentname Framework}
\label{sec:agent}

\begin{figure*}[!t]
    \centering
    \includegraphics[width=0.9\linewidth]{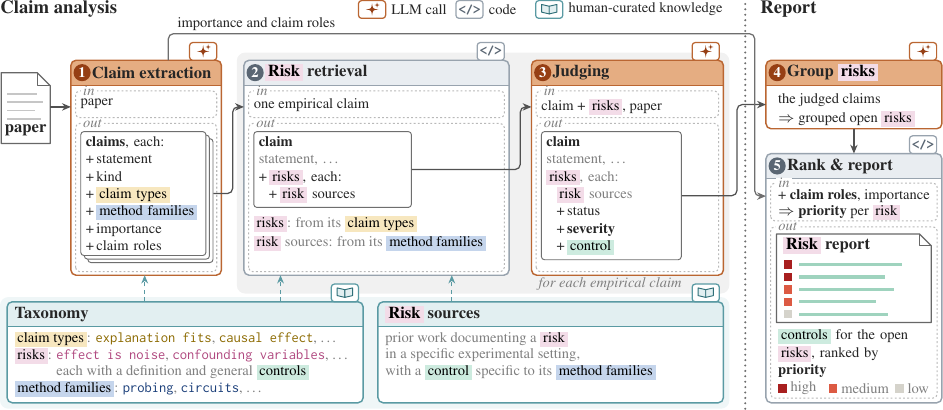}
    \caption{The \agentname pipeline. Step 1 extracts the paper's claims and matches each to \ct{claim types} and \mf{method families} using our taxonomy (\S~\ref{sec:taxonomy}). Step 2 retrieves candidate \rk{risks} and relevant risk sources for each empirical claim. Step 3 judges whether each \rk{risk} is addressed and tailors a \cl{control} to its setup. Steps 4 and 5 rank open \rk{risks} and \cl{controls} by priority in a final report.}
    \label{fig:agent_pipeline}
\end{figure*}

Figure~\ref{fig:agent_pipeline} details \agentname's framework.\footnote{Full details of all steps in Table~\ref{tab:stages} (\S\ref{app:stages}); system instructions for the LLM steps at \repo{prompts}.} 
In step 1, an LLM reconstructs the argumentative structure of the paper by extracting claims and identifying their relationships. We distinguish three kinds of claims: \emph{theoretical claims}, supported by formal arguments; \emph{empirical claims}, supported by experimental evidence; and \emph{generalized claims}, which express higher-level conclusions supported by theoretical and empirical claims.
For each empirical claim, the LLM also labels its \ct{claim types} and \mf{method families} (\S\ref{sec:taxonomy}), its importance to the paper, and its \emph{role} in supporting each associated generalized claim.
In step 2, the pipeline retrieves potentially applicable \rk{risks} based on each empirical claim's \ct{claim types}, together with the sources (e.g., published papers) documenting these risks for the corresponding \mf{method families}. In step 3, an LLM judges each empirical claim in a separate call: it decides whether each \rk{risk} applies and whether the paper controls for it, rates the \emph{severity} of each open \rk{risk} (its threat to the claim), and recommends a control, adapted from a \rk{risk} source or from the \rk{risk}'s general controls. The \emph{priority} of a risk reflects its potential impact on the paper's conclusions, combining its severity with the role of the empirical claim and the importance of the generalized claim it supports (see Figure~\ref{fig:priority} in~\S\ref{app:report}). In the rest of the work, we focus on high-priority missing controls (controls for a high-severity risk for an empirical claim central to a headline generalized claim). Steps 4 \& 5 compile the open \rk{risks}, ranked by priority, into a report (\S\ref{app:report}).

To assess the reliability of our LLM-based pipeline steps and inform model selection, we conduct a cross-model evaluation of their outputs.
For claim extraction, we use Claude Haiku-5.5, Sonnet-5.5, and Opus-5.5 to independently extract claims from 100 papers sampled from our corpus (\S\ref{sec:nlp_analysis}).
Each model then evaluates the extractions produced by all three models, assessing whether each claim is supported by the paper (\textit{precision}) and identifying omitted claims (\textit{coverage}).

We observe consistent trends across judges, with all three ranking Opus-5.5 highest (Table~\ref{tab:annotator_analysis}, \S\ref{app:extended_analyses}). 
Its estimated precision and coverage are roughly 93\% and 89\%. 
Haiku-5.5, despite its substantially lower cost (\S\ref{app:cost}), achieves roughly 88\% precision and 75\% coverage.\footnote{On the high-priority empirical claims central to our main analysis, Haiku-5.5 reaches 89.5\% precision under Opus-5.5, the top model across judges (Table~\ref{tab:annotator_analysis_high_priority}, \S\ref{app:extended_analyses}).} 
While this consistency provides some evidence of claim-extraction reliability and informs the cost--quality trade-off, these estimates rely on LLM judgments rather than independent human annotations. 
In particular, models may share systematic biases in both claim extraction and evaluation. 
A large-scale human annotation study would be necessary to establish the accuracy and completeness of the extracted claims.





\begin{figure}[!ht]
    \centering
    \includegraphics[width=0.8\linewidth]{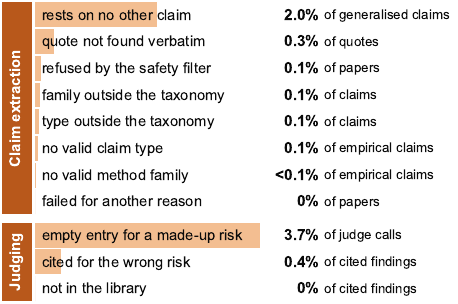}
    \caption{Frequency of instruction-following failures during \agentname's two LLM stages (claim extraction and judging) across the corpus audit (\S~\ref{sec:nlp_analysis}).}
    \label{fig:failure_analysis}
\end{figure}

\begin{figure*}[!t]
    \centering
    \includegraphics[width=0.9\textwidth]{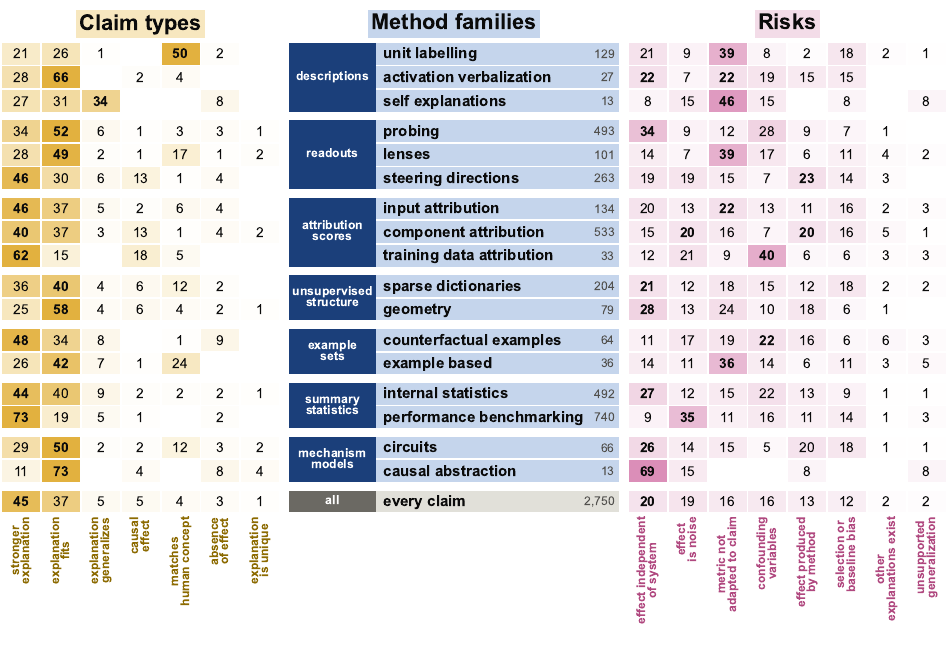}
    \caption{Distribution of potentially missing high-priority controls for each \mf{method family} across \ct{claim types} and \rk{risks} (in \%), with total counts next to each family and aggregates in the bottom row. Families with fewer than 10 missing controls and \emph{other} are omitted (but retained in \emph{every claim}); \rk{risks} rounding to 0\% are omitted.}
    \label{fig:analysis_risk}
\end{figure*}

\subsection{Instruction Following Failures}
\label{sec:error_analysis}
Figure~\ref{fig:failure_analysis} documents the failures encountered during the large-scale corpus analysis described in~\S\ref{sec:nlp_analysis}. Failures remain rare. The most frequent failures occur during judging: besides assessing every candidate risk, the judge adds an empty entry under a made-up risk name, which the pipeline drops.

%% file: latex/nlp_analysis.tex
\section{Evaluation of Past Three Years of Interpretability Research in NLP}
\label{sec:nlp_analysis}

Next, we use \agentname to conduct a retrospective analysis of empirical claims in interpretability research published in major NLP and ML conferences.
We instruct Qwen3-14B (\citealp{yang2025qwen3}; thinking-mode off) to filter interpretability papers focused on language as the input modality\footnote{System instructions: \repo{corpus}.} from the proceedings of NeurIPS, ICML, ICLR, ACL, EMNLP, EACL, NAACL and COLM between 2024 and 2026. This resulted in 1{,}993 papers\footnote{Distribution of papers over conferences \& years and the claims extracted from them in Table~\ref{tab:corpus_analysis} (\S~\ref{app:extended_analyses}).}, on which we applied \agentname using Claude Haiku-5.5 (medium effort).\footnote{Haiku refused 2 papers during extraction; figures exclude 36 claims: 1 refused during judging, 18 lacking a valid type, 17 with no applicable risk.}

\begin{figure}[!t]
    \centering
    \includegraphics[width=0.9\linewidth]{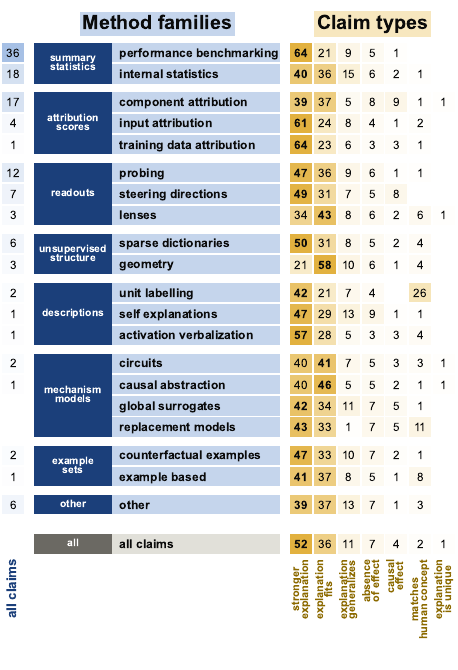}
    \caption{Distribution of \ct{claim types} within each \mf{method family} (in \%), alongside the overall share of each \mf{method family} (left column) and \ct{claim type} (bottom row) across all judged empirical claims.}
    \label{fig:analysis_method_claim_distribution}
\end{figure}

\paragraph{\mf{Method Families} and \ct{Claim Types}.} 
We first report the distribution of \mf{method families} and \ct{claim types} across the corpus in Figure~\ref{fig:analysis_method_claim_distribution}, with further descriptive results in~\S\ref{app:extended_analyses}.
Methods based on summary statistics dominate, particularly \methodfamily{performance benchmarking}, which seeks to understand models through behavioral analysis. Causal methods, such as \methodfamily{component attribution}, also constitute a substantial fraction (17\%). Unsurprisingly, the most prevalent claim type is \claimtype{stronger explanation}, reflecting the intuition of testing competing hypotheses by assessing which one better fits the observed data.


\paragraph{Risk Analysis.}
We now investigate which experimental setups are most prone to high-priority missing controls, i.e., those whose outcomes could invalidate a central claim of a paper.
Figure~\ref{fig:analysis_risk} reports the distribution of identified missing \cl{controls} across \ct{claim types} and \rk{risks} for each \mf{method family}.
Unsurprisingly, missing controls across method families predominantly concern \claimtype{explanation fits} and \claimtype{stronger explanation} claims, as their validity critically depends on ruling out alternative hypotheses. The most prevalent risk is \risk{effect independent of system}, corresponding to the absence of controls applying the interpretability pipeline to randomized or untrained networks to rule out dead salmon effects.


%% file: latex/related_work.tex
\section{Related Work}
\label{sec:related_work}

\paragraph{Automated Reviewing.}
A growing body of work explores the use of LLMs to provide automated feedback on scientific papers, often aiming to mimic human peer review~\cite{gao2024reviewer2,idahl2025openreviewer,weng2025cycleresearcher,zhu2025deepreview} or multi-agent reviewing workflows~\cite{d2024marg,jin2024agentreview,gao2025reviewagents,biswas2026ai}. However, such systems often produce generic feedback while overlooking substantive methodological flaws~\cite{zhou2024llm,baumann2026position}. In contrast, \agentname sidesteps the publication process and focuses specifically on the empirical validity of AI interpretability claims.
Rather than relying on LLMs to provide scientific judgments, we ground the analysis in an expert-curated knowledge base and leverage LLMs for the specific task of claim extraction.


\paragraph{Taxonomies of Methods, Claims, and Errors.}
Formal taxonomies give shared vocabularies for making evidence comparable and auditable. They range from ontologies of experiments and claim--evidence relations in life sciences~\cite{ashburner2000gene,soldatova2006ontology,bandrowski2016ontology,chibucos2014standardized,brush2016sepio} to catalogs of validity threats and reporting failures in social sciences and machine learning~\cite{shadish2002experimental,kapoor2023leakage}.

General frameworks of errors, including threats to validity \citep{shadish2002experimental}, total survey error \citep{groves_survey_2011}, and canonical experimental errors \citep{mayo_error_1996}, already capture many ways empirical claims can fail, and provide the foundation for our \rk{risks} (Table~\ref{tab:risk_crosswalk}). However, these frameworks, designed to estimate population quantities or treatment effects, do not capture certain risks specific to studying the internal mechanisms of trained networks: comparing computational explanations to non-computational nulls only, asserting the uniqueness of an explanation in the presence of multiple mechanisms, or assuming that information decodable from a network plays a role in its behavior. Furthermore, they do not specify which control can rule out a given risk for a particular method, such as probing or activation patching.

Conversely, while interpretability surveys \citep{ferrando2024primerinnerworkingstransformerbased, molnar2025, sharkey2025open, barez2026understanding} provide a complementary perspective, organizing methods by technique, goal, or safety application, they do not systematically characterize the ways results obtained with those methods can be misinterpreted.

We combine these perspectives: we draw \rk{risks} and \ct{claim types} from general frameworks of error, and adapt them to the inference pipeline of \citet{meloux2026the}, thus extending them with risks specific to neural networks. We then build a library of risk sources that instantiate these \rk{risks} in the empirical setup of a specific \mf{method family}, together with concrete \cl{controls} (\S\ref{sec:taxonomy}) for the setup.

\paragraph{Field-Wide Analyses of Research Practice.}
Large-scale studies of research practices have previously exposed systematic methodological issues across machine learning, NLP, and causal inference, including reproducibility gaps~\cite{gundersen2018state,pineau2021improving}, weak baselines~\cite{ferrari2019we}, flawed evaluations~\cite{card2020little,marie2021scientific}, and $p$-hacking~\cite{brodeur2020methods}.
Similar investigations in neuroscience and psychology have been instrumental in identifying widespread threats to scientific validity and motivating methodological reforms~\cite{button2013power,nuijten2016prevalence,open2015estimating}. In AI interpretability, existing field-wide analyses have focused on evaluation practices~\cite{nauta2023anecdotal} or community impact~\cite{mosbach2024insights}.
Our analysis instead examines the empirical support for individual interpretability claims at scale, assessing the extent to which known methodological risks are accounted for in current research practices. 


%% file: latex/discussion.tex
\section{Discussion}
\label{sec:discussion}

\paragraph{Supporting scientific practice.}
The main goal of this work is to organize the specialized methodological knowledge emerging from research on the challenges in AI interpretability to facilitate the future work of researchers.
Our field-wide analysis is not intended to criticize individual papers, but to identify collective opportunities for methodological improvement. As the field grows, keeping up with documented pitfalls and their associated safeguards becomes increasingly challenging. We view \agentname as a supporting tool that makes this knowledge more accessible and actionable.

\paragraph{Missing controls do not imply false discoveries.}
We emphasize that identifying a missing control, even a high-priority one, does not imply that the associated claim is incorrect. It means that an alternative explanation has not yet been ruled out.
Our analysis can thus only characterize exposure to known risks, not the prevalence of false discoveries. Conversely, the presence of recommended controls does not guarantee the validity of a claim.

\paragraph{An incomplete and evolving taxonomy.}
Our taxonomy is not exhaustive, nor does it aim to be: an inventory of all possible ways an experiment can go wrong would be unbounded, and ultimately unusable. Instead, we cover failure modes that are documented and for which known \cl{controls} exist. As such, our taxonomy reflects the current state of methodological research in AI interpretability, and is scoped relative to the framework of \citet{meloux2026the}.
This taxonomy should evolve as methods and evidence develop, and new \mf{method families}, \rk{risks} or risk sources can be added via a pull request. The risk sources do not uniformly cover all families; for those that do not yet have documented findings (Table~\ref{tab:library_sources}), the system falls back on findings from the same group or applicable to any method, as well as on the general \cl{controls} associated with each \rk{risk}. These families are the first priorities for expanding the library, alongside new families as methods emerge.
%
Finally, the taxonomy is not intended as a rigid checklist of \cl{controls} to systematically perform.
The relevance and importance of a control depend on the claim being made and the specifics of the experimental setup. Well-calibrated control priorities are essential to balance the strength of the empirical evidence with the practical costs of experimentation.

\paragraph{From retrospective auditing to prospective experimental design.}
While our field-wide analysis is retrospective, we believe the best value of \agentname lies in helping researchers stress-test their experimental protocols before running them.
Making specialized methodological knowledge available during experimental design could help prevent inconclusive experiments and reduce subsequent validation costs.
An important future work direction is investigating whether such assistance translates into more robust experimental designs, better-calibrated scientific claims, and ultimately fewer false discoveries.
More broadly, this approach could benefit other scientific disciplines where methodological knowledge is scattered across a rapidly evolving literature.

%% file: latex/limitations.tex
\section*{Limitations}
\label{sec:limitations}

\paragraph{Limitations of automated auditing.}
Claim extraction and risk assessment rely on LLMs and are therefore subject to errors that can propagate through the pipeline, resulting in both potentially overlooked risks and unnecessary control recommendations.
Grounding the analysis in an expert-curated taxonomy constrains the role of LLMs but does not eliminate these limitations.
The recommendations of \agentname should therefore inform, rather than replace, scientific judgment.

\paragraph{Need for human assessment.}
While our cross-model assessments provide some evidence of LLM annotation consistency, 
agreement between models does not establish their correctness, particularly given potentially shared systematic biases. 
A large-scale human expert assessment is needed to more reliably characterize the accuracy and completeness of claim extraction, the appropriateness of risk assignments, and the relevance of recommended controls. 
Such an assessment would also help quantify how annotation errors affect the conclusions of our field-wide analysis. 
More broadly, evaluating whether the recommendations of \agentname lead to better experimental designs and more robust empirical claims remains an important direction for future work.

%% file: latex/appendix/taxonomy.tex
\section{Taxonomy}
\label{app:taxonomy}

We list the taxonomy of \mf{method families} in Tables~\ref{tab:taxonomy_families} and \ref{tab:taxonomy_families_2}, \ct{claim types} in Table~\ref{tab:taxonomy_claim_types} and \rk{risks} and \cl{controls} in Table~\ref{tab:taxonomy_risks}.\footnote{Full entries at \repo{library/taxonomy.yaml}}

In Tables~\ref{tab:claim_crosswalk} and~\ref{tab:risk_crosswalk}, we further relate the \ct{claim types} and \rk{risks} to existing frameworks.

\begin{table*}[!t]
    \centering
    \footnotesize
    \settowidth{\famwidth}{\methodfamily{training data attribution}}
    \begin{tabularx}{\textwidth}{p{1.8cm}l>{\raggedright\arraybackslash}Xl>{\raggedright\arraybackslash}p{3.4cm}}
        \toprule
        \textbf{Group} & \mf{\textbf{Method family}} & \textbf{Explanation} & \textbf{Rung} & \textbf{Example methods} \\
        \midrule
        \multirow[t]{3}{1.8cm}{\raggedright Attribution scores} & \famsrc{input attribution}{\citet[\S3.1]{ferrando2024primerinnerworkingstransformerbased};\\\citet{molnar2025}} & Additive scores over input features: each feature has a contribution, and the output is approximated by the sum of contributions relative to a baseline input. & obs., cou. & gradients, Integrated Gradients, SmoothGrad \\
         & \famsrc{component attribution}{\citet[\S3.2]{ferrando2024primerinnerworkingstransformerbased};\\\citet{10.1162/COLI.a.572}} & Scores over internal components (units, heads, layers, edges, token positions) or over concept directions in activation space, derived from the effect of intervening on them or from gradients. & int., cou. & activation patching, causal tracing, causal mediation analysis \\
         & \famsrc{training data attribution}{\citet{hammoudeh_training_2024}} & Scores over training examples for an output. & cou. & influence functions, TracIn, datamodels \\
        \midrule
        \multirow[t]{4}{1.8cm}{\raggedright Mechanism models} & \famsrc{circuits}{\citet[\S3.2.3]{ferrando2024primerinnerworkingstransformerbased}; \\\citet{sharkey2025open}} & Subgraphs of the model's computational graph (components or edges) claimed to carry the mechanism behind a behavior. & int., cou. & ACDC, EAP and EAP-IG with pruning, path-patching circuits \\
         & \famsrc{causal abstraction}{\citet{JMLR:v26:23-0058}} & High-level algorithms (causal models) together with maps, usually learned, from the network's internal variables to the algorithms' variables. & int., cou. & interchange interventions, distributed alignment search, subspace activation patching \\
         & \famsrc{replacement models}{\citet[\S2.1.2]{sharkey2025open}} & Interpretable models substituted for part of the network: sparse units computing a layer's output from its input (usually with error terms), a decomposition of the weights into components each used by few inputs, or a layer of human-named concepts the output is computed from. & obs., int. & transcoders, cross-layer transcoders (the replacement models behind attribution graphs), skip transcoders \\
         & \famsrc{global surrogates}{\citet{10.1145/3236009}; \\\citet[ch.~25]{molnar2025}} & Simple, readable models of the whole input-output function, ignoring the internals (the global counterpart of input attribution). & obs. & distillation into decision trees or rules, symbolic regression, linear surrogate models \\
        \midrule
        \multirow[t]{3}{1.8cm}{\raggedright Readouts} & \famsrc{probing}{\citet{belinkov-2022-probing}; \\\citet[\S4.1]{ferrando2024primerinnerworkingstransformerbased}} & Classifiers or regressors, usually linear or shallow, trained to predict a target variable (external labels or properties of the input) from internal activations. & obs., int. & linear probe, MLP probe, structural probe \\
         & \famsrc{lenses}{\citet[\S4.3]{ferrando2024primerinnerworkingstransformerbased}} & Maps from intermediate activations to the model's output vocabulary, either the model's own unembedding or a map trained per layer. & obs. & logit lens, tuned lens, attention lens \\
         & \famsrc{steering directions}{\citet[\S4.2]{ferrando2024primerinnerworkingstransformerbased}; \\\citet[\S3.2.2]{sharkey2025open}} & Directions in activation space claimed to represent a concept or behavior, shown by adding or subtracting them to change the model's output. & int. & steering vectors, activation addition, contrastive activation addition \\
        \bottomrule
    \end{tabularx}
    \caption{\textbf{\mf{Method families} by group}, along with the causal level (rung) of the queries checking the explanation (observational, interventional, counterfactual).}
    \label{tab:taxonomy_families}
\end{table*}

\begin{table*}[!t]
    \centering
    \footnotesize
    \settowidth{\famwidth}{\methodfamily{performance benchmarking}}
    \begin{tabularx}{\textwidth}{p{1.8cm}l>{\raggedright\arraybackslash}Xl>{\raggedright\arraybackslash}p{3.4cm}}
        \toprule
        \textbf{Group} & \mf{\textbf{Method family}} & \textbf{Explanation} & \textbf{Rung} & \textbf{Example methods} \\
        \midrule
        \multirow[t]{3}{1.8cm}{\raggedright Descriptions} & \famsrc{unit labelling}{\citet{10136140}}  & Pairings of a unit, latent or direction with a human-interpretable concept or short description, based on what activates it. & obs. & network dissection, top-activating examples, auto-interpretability (explanation and simulation scoring) \\
         & \famsrc{activation verbalization}{\citet[\S4.3]{ferrando2024primerinnerworkingstransformerbased}} & Texts describing the content of an internal state, produced by decoding the activation with a model (the model itself or another one, possibly trained for this). & obs., int. & Patchscopes, SelfIE, LatentQA \\
         & \famsrc{self explanations}{\citet[\S4.5]{lyu-etal-2024-towards}} & Texts stating the causes of an output, written by the model about its own reasoning or by another model about its behavior. & cou. & chain of thought, self-explanations, LLM-written explanations of behavior \\
        \midrule
        \multirow[t]{2}{1.8cm}{\raggedright Unsupervised structure} & \famsrc{sparse dictionaries}{\citet[\S2.1.2]{sharkey2025open}; \\\citet[\S4.2]{ferrando2024primerinnerworkingstransformerbased}} & Sets of directions, learned without labels and usually sparse, that reconstruct the activations at one or more sites; their units are then studied one by one. & obs., int. & sparse autoencoders, crosscoders (including for model diffing), and non-sparse decompositions such as PCA \\
         & \famsrc{geometry}{\citet{bereska_mechanistic_2024}; \\\citet{lee-etal-2026-survey}; \citet{modell2025originsrepresentationmanifoldslarge}} & Low-dimensional geometric structures in activation space (circles, curves, simplices, subspaces) on which a specific variable or set of states is encoded, possibly with how components transform them. & obs., int. & feature manifolds, clustering SAE latents into multi-dimensional features, regression or PCA onto a hypothesized shape \\
        \midrule
        \multirow[t]{2}{1.8cm}{\raggedright Summary statistics} & \famsrc{performance benchmarking}{\citet{MLSYS2021_0184b0cd}} & Scalar summaries of how well the model performs (accuracy, calibration, perplexity) on a chosen set of inputs. & obs. & standard benchmarks, challenge sets, CheckList \\
         & \famsrc{internal statistics}{\citet{10.1145/3728458}; \\\citet{NEURIPS2019_cfcce062}} & Summary statistics of the model's internals, related to its behavior or to its training. & obs. & intrinsic dimension estimators (e.g. TwoNN), anisotropy measures, CKA \\
        \midrule
        \multirow[t]{2}{1.8cm}{\raggedright Example sets} & \famsrc{counterfactual examples}{\citet[ch.~15]{molnar2025}; \\\citet{vermacf}; \citet{guidotti_counterfactual_2024}} & Alternative inputs that differ from the original in a small or plausible way and change the output. & cou. & counterfactual explanations, contrastive edits, minimal-pair explanations \\
         & \famsrc{example based}{\citet[ch.~26, 31]{molnar2025}} & Sets of inputs or learned prototypes chosen by similarity. & obs. & prototypes, ProtoPNet, nearest neighbors in representation space \\
        \midrule
        -- & \methodfamily{other} & A method that fits none of the families above. & & \\
        \bottomrule
    \end{tabularx}
    \caption{\textbf{\mf{Method families}} (continued from Table~\ref{tab:taxonomy_families}).}
    \label{tab:taxonomy_families_2}
\end{table*}

\begin{table*}[!t]
    \centering
    \small
    \begin{tabularx}{\textwidth}{l>{\raggedright\arraybackslash}X>{\raggedright\arraybackslash}X}
        \toprule
        \ct{\textbf{Claim type}} & \textbf{Definition} & \textbf{Example} \\
        \midrule
        \claimtype{explanation fits} & Some explanation fits the behavior. & `We find a circuit with 90\% faithfulness on IOI'. \\
        \claimtype{causal effect} & The model uses this to produce the behavior. & `The model uses this direction to track sentiment'. \\
        \claimtype{explanation is unique} & Only this explanation or location fits (exclusivity). & `The IOI circuit', `the fact is stored in MLP 5'. \\
        \claimtype{explanation generalizes} & The claim holds beyond what was tested. & `LMs represent truth linearly'. \\
        \claimtype{stronger explanation} & One method or model does better than another. & `SAE probes beat linear probes out of distribution'. \\
        \claimtype{matches human concept} & A unit or direction matches a human concept. & `Latent 1234 is a Golden Gate feature'. \\
        \claimtype{absence of effect} & Something is not represented or not used (a negative claim, whose typical failure is a false negative). & `This head is unimportant for refusal'. \\
        \bottomrule
    \end{tabularx}
    \caption{\textbf{\ct{Claim types}.}}
    \label{tab:taxonomy_claim_types}
\end{table*}

\begin{table*}[!t]
    \centering
    \small
    \begin{tabularx}{\textwidth}{>{\raggedright\arraybackslash}p{4.8cm}>{\raggedright\arraybackslash}Xl>{\raggedright\arraybackslash}X>{\raggedright\arraybackslash}p{2.6cm}l}
        \toprule
        \ct{\textbf{Claim type}} & \textbf{Logical form} & \textbf{Rung} & \textbf{Test design} & \textbf{Validity} & \textbf{Mayo} \\
        \midrule
        \claimtype{explanation fits}: $\exists e{:}\ L_\mu(e)\le\varepsilon$ & existential: verifiable, not falsifiable & any & superiority to a null & statistical conclusion & (a) \\ \addlinespace[3pt]
        \claimtype{absence of effect}: no $e$ in the target subset fits, or a null effect & universal: falsifiable, not verifiable & any & equivalence & statistical conclusion (power) & (a) \\ \addlinespace[3pt]
        \claimtype{explanation is unique}: exactly one $e$ fits, up to symmetries & existential, and universal over rivals & any & identification & construct & (b), (c) \\ \addlinespace[3pt]
        \claimtype{causal effect}: $\hat e$ answers interventional or counterfactual queries & universal over interventions & 2 or 3 & superiority under intervention & internal & (c) \\ \addlinespace[3pt]
        \claimtype{explanation generalizes}: $\hat e$ fits under a $\mu'$ with broader support & universal over settings & transport & generalizability & external & (d) \\ \addlinespace[3pt]
        \claimtype{stronger explanation}: $L_\mu(\hat e_1) < L_\mu(\hat e_2)$ & statistical: needs a decision rule & any & superiority or non-inferiority & statistical conclusion & (b) \\ \addlinespace[3pt]
        \claimtype{matches human concept}: a map from $\mathcal{E}$ to human concepts is correct & outside the task & none & --- & construct & --- \\
        \bottomrule
    \end{tabularx}
    \caption{\textbf{\ct{Claim types} and existing classifications of claims.}
    The logical form denotes existential and universal statements from \citet{popp-logi}.
    Rungs are taken from Pearl's causal hierarchy \citep{pearl_cht}, with transport from \citet{transportability}.
    Test design uses the trial types of the ICH E9 guideline \citep[\S3.3]{ich_1998} (superiority, equivalence or non-inferiority; equivalence testing from \citealp{lakens_2017}), completed with identification \citep{10.1214/aoms/1177729837,manski_identification_1995} and generalizability \citep{Yarkoni_2022}.
    Validity lists the four validity types of \citet{shadish2002experimental}, with construct validity from \citet{cronbach_construct_1955}.
    The last column contains the canonical errors of \citet{mayo_error_1996}: (a) mistaking artifacts or chance for real effects, (b) mistakes about the value of a parameter, (c) mistakes about a causal factor, (d) mistakes about the assumptions of the data.}
    \label{tab:claim_crosswalk}
\end{table*}

\begin{table*}[!t]
    \centering
    \small
    \begin{tabularx}{\textwidth}{>{\raggedright\arraybackslash}p{3.2cm}>{\raggedright\arraybackslash}X>{\raggedright\arraybackslash}p{4.6cm}}
        \toprule
        \rk{\textbf{Risk}} & \textbf{Rival hypothesis} and \cl{\textbf{general control}} & \ct{\textbf{Claim types}} \\
        \midrule
        \risk{task not well defined} & The claim does not say what is explained, by what kind of explanation, or how success is measured.\newline \cl{Control:} N/A (the query distribution, explanation class and success metric must be stated). & all \\ \addlinespace[3pt]
        \risk{effect is noise} & The result may be sampling noise.\newline \cl{Control:} show the result is stable across the relevant sources of variation. & all \\ \addlinespace[3pt]
        \risk{selection or baseline bias} & The result may be the lucky winner of a search, or win only against weak or missing baselines.\newline \cl{Control:} show the selected result survives the search that produced it (and report search size). & all \\ \addlinespace[3pt]
        \risk{effect independent of system} & An untrained network would show the same result.\newline \cl{Control:} compare the result with the same analysis on a null that keeps the architecture but destroys the learned mechanism. & \claimtype{explanation fits}, \claimtype{explanation is unique}, \claimtype{causal effect}, \claimtype{matches human concept}, \claimtype{stronger explanation} \\ \addlinespace[3pt]
        \risk{confounding variables} & Input cues correlated with the property may produce the result.\newline \cl{Control:} show the result holds when the target property is decoupled from correlated cues. & \claimtype{explanation fits}, \claimtype{causal effect}, \claimtype{matches human concept}, \claimtype{explanation generalizes}, \claimtype{stronger explanation}, \claimtype{absence of effect} \\ \addlinespace[3pt]
        \risk{effect produced by method} & The method itself may create the result.\newline \cl{Control:} show the result does not depend on the method's own choices. & all \\ \addlinespace[3pt]
        \risk{other explanations exist} & Other explanations fit the evidence equally well.\newline \cl{Control:} show the alternatives fit worse. & \claimtype{explanation is unique}, \claimtype{causal effect}, \claimtype{matches human concept}, \claimtype{absence of effect} \\ \addlinespace[3pt]
        \risk{causal level mismatch} & Information is present, but the model may not use it.\newline \cl{Control:} intervene on the information and show the behavior depends on it. & \claimtype{explanation is unique}, \claimtype{causal effect}, \claimtype{matches human concept} \\ \addlinespace[3pt]
        \risk{unsupported generalization} & The result may hold only where it was tested.\newline \cl{Control:} show the result holds across the range the claim covers. & all \\ \addlinespace[3pt]
        \risk{metric not adapted to claim} & The metric or judge may not track the claimed property.\newline \cl{Control:} show the metric or judge discriminates cases where the property is present from cases where it is absent. & all \\
        \bottomrule
    \end{tabularx}
    \caption{\textbf{\rk{Risks}.} Each \rk{risk} is listed with its corresponding rival hypothesis, its general \cl{control} (applicable when no \mf{method family}-specific \cl{control} exists), and the \ct{claim types} to which it may apply.}
    \label{tab:taxonomy_risks}
\end{table*}

\begin{table*}[!t]
    \centering
    \small
    \begin{tabularx}{\textwidth}{>{\raggedright\arraybackslash}p{3.0cm}>{\raggedright\arraybackslash}X>{\raggedright\arraybackslash}p{2.7cm}>{\raggedright\arraybackslash}Xll}
        \toprule
        \rk{\textbf{Risk}} & \textbf{Rival hypothesis} & \textbf{Survey error} & \textbf{Threat to validity} & \textbf{Mayo} & \textbf{Attack} \\
        \midrule
        \risk{task not well defined} & The claim does not say what is explained, by what kind of explanation, or how success is measured. & --- & Inadequate Explication of Constructs & (d) & --- \\ \addlinespace[3pt]
        \risk{effect is noise} & The result may be sampling noise. & sampling error & Low Statistical Power; Unreliability of Measures; Violated Assumptions of Statistical Tests; Inaccurate Effect Size Estimation & (a) & undermining \\ \addlinespace[3pt]
        \risk{selection or baseline bias} & The result may be the lucky winner of a search, or win only against weak or missing baselines. & nonresponse and adjustment error (analogy) & Fishing and the Error Rate Problem & (a) & undermining \\ \addlinespace[3pt]
        \risk{effect independent of system} & An untrained network would show the same result. & --- & --- (the no-treatment control) & (a) & undercutting \\ \addlinespace[3pt]
        \risk{confounding variables} & Input cues correlated with the property may produce the result. & --- & Construct Confounding & (c) & undercutting \\ \addlinespace[3pt]
        \risk{effect produced by method} & The method itself may create the result. & measurement and processing error & Reactivity to the Experimental Situation; Instrumentation & (a) & undermining \\ \addlinespace[3pt]
        \risk{other explanations exist} & Other explanations fit the evidence equally well. & --- & --- & (c) & rebutting \\ \addlinespace[3pt]
        \risk{causal level mismatch} & It is there, but the model may not use it. & --- & --- & (c) & undercutting \\ \addlinespace[3pt]
        \risk{unsupported generalization} & The result may hold only where it was tested. & coverage error & threats to external validity (Table~3.2) & (d) & undercutting \\ \addlinespace[3pt]
        \risk{metric not adapted to claim} & The metric or judge may not track the claimed property. & validity; specification error & Inadequate Explication of Constructs; Mono-Operation Bias; Mono-Method Bias & (b) & undercutting \\
        \bottomrule
    \end{tabularx}
    \caption{\textbf{\rk{Risks} against established frameworks.} We compare our taxonomy with \textbf{(a)} the error sources of total survey error \citep{groves_survey_2011}, with specification error from \citet{p.biemer_total_2020}; \textbf{(b)} the named threats to validity of \citet{shadish2002experimental}; \textbf{(c)} the canonical errors of \citet{mayo_error_1996} (as in Table~\ref{tab:claim_crosswalk}); \textbf{(d)} ways the rival can attack a claim \citep{pollock_defeasible_1987,prakken_abstract_2010}: \emph{undermining} denies the evidence (the effect is not real, or not the model's), \emph{undercutting} denies that the evidence supports the claim, and \emph{rebutting} supports an incompatible conclusion.
    }
    \label{tab:risk_crosswalk}
\end{table*}

%% file: latex/appendix/implementation_details.tex
\section{Implementation Details}
\label{app:implementation}

\subsection{Pipeline Stages}
\label{app:stages}

Table~\ref{tab:stages} defines the attributes in each of \agentname's five stages (\S\ref{sec:agent}).

\begin{table*}[!t]
\centering
\scriptsize
\renewcommand{\arraystretch}{1.15}
\begin{tabularx}{\textwidth}{@{}>{\raggedright\arraybackslash}p{1.9cm} l >{\raggedright\arraybackslash}X@{}}
\toprule
\textbf{Stage} & \textbf{By} & \textbf{Attribute} \\
\midrule
\multirow[t]{7}{=}{1. Claim Extraction\newline\textit{per item}} & LLM & \textbf{Kind.} \textit{Empirical claim}: the paper's answer to a question it investigates with its own experiments or analyses, with the setting it was observed in. \textit{Generalised claim}: a generalisation or inference the paper draws from its empirical claims or theoretical results. \textit{Theoretical result}: a formal statement the paper argues mathematically; not assessed for \rk{risks}. \\
& & \textbf{Statement.} The item restated in one self-contained sentence, with its scope and the paper's strength of wording\textsuperscript{a}; with a verbatim quote and its location. \\
& & \textbf{\ct{Claim types}.} Every type that fits the item (Table~\ref{tab:taxonomy_claim_types}). \\
& & \textbf{\mf{Method families}.} The kinds of interpretability evidence the item rests on (Tables~\ref{tab:taxonomy_families}--\ref{tab:taxonomy_families_2}). \\
& & \textbf{Evidence, models, scope.} What the paper offers for the item (e.g.\ a table, a figure, a proof); the models it is about; what its wording implies about generality. \\
& & \textbf{Importance.} \textit{Headline}: stated in the abstract, contributions or conclusion. \textit{Supporting}: it supports a headline claim. \textit{Minor}: neither. \\
& & \textbf{Claim roles} (empirical claims and theoretical results). Its role in each generalised claim drawn from it. \textit{Central}: the generalised claim would not stand without it. \textit{Supporting}: one of several lines of evidence. \textit{Minor}: an illustration or side result. \\
\midrule
\multirow[t]{3}{=}{2. Risk Retrieval\newline\textit{per empirical claim}} & Code & \textbf{Candidate \rk{risks}.} Every \rk{risk} that threatens one of the claim's \ct{types} (Table~\ref{tab:taxonomy_risks}). \\
& & \textbf{\rk{Risk}} (per candidate risk)\textbf{.} Its definition, when it applies and when it does not, diagnostic questions and general \cl{controls}. \\
& & \textbf{Risk sources.} Up to five prior works documenting the \rk{risk} in a specific setting, each with its result, its \cl{control} and caveats, marked \textit{same method} (one of the claim's \mf{method families}), \textit{related method} (another family of the same group) or \textit{any method}, preferred in this order\textsuperscript{b}. \\
\midrule
\multirow[t]{5}{=}{3. Judging\newline\textit{per empirical claim and candidate risk}} & LLM & \textbf{Status.} \textit{Addressed}: the \rk{risk} applies and the paper handles it. \textit{Partially addressed}: handled incompletely (e.g.\ one baseline of several needed). \textit{Unaddressed}: the risk applies and nothing in the paper handles it. \textit{Not applicable}: the risk does not bear on the claim as stated. \textit{Unclear}: the paper does not give enough detail to tell. \\
& & \textbf{Severity} (unaddressed, partially addressed, unclear). \textit{High}: a plausible outcome of the \cl{control} would falsify the claim. \textit{Medium}: the claim would likely survive, with narrower scope or weaker strength. \textit{Low}: a minor caveat. \textit{None} otherwise. \\
& & \textbf{Rationale and evidence.} One or two sentences, and the quote or location in the paper behind the decision. \\
& & \textbf{\cl{Control}} (unaddressed, partially addressed, unclear). The cheapest concrete test that would settle the \rk{risk} for this paper, adapted from a risk source's \cl{control} or, if none fits, from the risk's general \cl{controls}. \\
& & \textbf{Verdict} (per claim). \textit{Supported}, \textit{partially supported} (scope or strength should be narrowed), \textit{fragile} (cheap checks are missing), \textit{underspecified}, \textit{overextended} (goes beyond the evidence) or \textit{not assessable}. \\
\midrule
\multirow[t]{2}{=}{4. Group Risks\newline\textit{per paper}} & LLM & \textbf{Group.} Open \rk{risks} whose \cl{controls} are the same kind of check (e.g.\ the same null model or baseline), across claims and \rk{risks}. \\
& & \textbf{Class.} \textit{Key}: a plausible outcome would overturn or substantially weaken a headline claim, or an item with a central role in a headline claim. \textit{Routine}: a standard check expected of any paper using these methods (e.g.\ seeds, nulls). \textit{Secondary}: a paper-specific check that could only weaken a non-central claim, or narrow a central one. \textit{Minor}: needs no new result. \\
\midrule
\multirow[t]{2}{=}{5. Rank \& Report\newline\textit{per paper}} & Code & \textbf{Priority} (per open \rk{risk}). From severity, claim role and importance (Figure~\ref{fig:priority}). \\
& & \textbf{Report.} The groups ranked by class, then by their highest priority. \\
\bottomrule
\end{tabularx}
\caption{\textbf{The five stages of \agentname and the attributes they add.} Stages 1 and 3 read the paper text, capped at 95k tokens (no bibliography; main text before the appendix). System instructions for the LLM stages (1, 3 and 4): \repo{prompts}.
\textsuperscript{a}Verbatim quotes often rely on local context (e.g.\ ``this effect''), state scope elsewhere, or combine distinct claims.
\textsuperscript{b}Ties broken by evidence kind (theoretical, mixed, empirical, argued); sources for unrelated families are excluded.}
\label{tab:stages}
\end{table*}

\subsection{Report}
\label{app:report}

\begin{figure}[!ht]
    \centering
    \includegraphics[width=\linewidth]{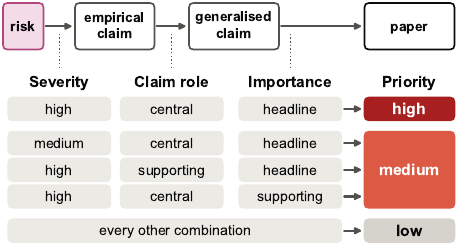}
    \caption{An open \rk{risk}'s priority is decided by combining its severity to an empirical claim, that claim's role in a generalised claim (taking the highest across any it supports, or its own importance if none), and the generalised claim's importance to the paper.}
    \label{fig:priority}
\end{figure}

Steps 4 and 5 turn the judgements into the report for the authors; our analyses do not use them. Step 4 groups open \rk{risks} based on similar \cl{controls} and labels each group \textit{key} (could overturn a headline claim), \textit{routine} (a standard check), \textit{secondary} (specific to the paper, on a non-central claim) or \textit{minor} (no new result needed); step 5 orders the groups by class, then by priority (Figure~\ref{fig:priority}), into the risk report.

\subsection{Risk Sources}
\label{app:findings_library}

Table~\ref{tab:library_sources} lists the risk source papers by \mf{method family}. Each source gives its setting, its result and what it implies, the \rk{risks} it is evidence for, the \mf{method families} it applies to, and a \cl{control} with the conditions under which it applies. A claim whose \mf{method family} has no risk source receives sources for other families in the same group, then sources applicable to any method (Table~\ref{tab:stages}, stage 3).

\input{latex/appendix/sources_table}

%% file: latex/appendix/sources_table.tex
\begin{table*}[!t]
    \centering
    \small
    \begin{tabularx}{\textwidth}{llr>{\raggedright\arraybackslash}X}
        \toprule
        \textbf{Group} & \mf{\textbf{Method family}} & \textbf{Findings} & \textbf{Sources} \\
        \midrule
        \multirow{3}{*}{Attribution scores}
            & \methodfamily{input attribution} & 8 & \citealp{adebayo2018sanity, dombrowski2019explanations, Ghorbani_Abid_Zou_2019, bilodeau2024impossibility} \\
            & \methodfamily{component attribution} & 17 & \citealp{hase2023does, makelov2024subspace, mcgrath2023hydraeffectemergentselfrepair, ramaswamy2023overlooked, piratla2024estimationconceptexplanationsuncertainty, zhang2024towards, meloux2026mechanistic, meloux2026the} \\
            & \methodfamily{training data attribution} & 1 & \citealp{Ghorbani_Abid_Zou_2019} \\
        \midrule
        \multirow{4}{*}{Mechanism models}
            & \methodfamily{circuits} & 3 & \citealp{melouxeverything, meloux2026mechanistic, meloux2026the} \\
            & \methodfamily{causal abstraction} & 4 & \citealp{makelov2024subspace, melouxeverything, sutter2026non} \\
            & \methodfamily{replacement models} & -- & -- \\
            & \methodfamily{global surrogates} & -- & -- \\
        \midrule
        \multirow{3}{*}{Readouts}
            & \methodfamily{probing} & 13 & \citealp{conneau-etal-2018-cram, hewitt2019structural, maudslay2021syntactic, ravichander-etal-2021-probing, heindrich2025do, kantamneni2025are, meloux2026the} \\
            & \methodfamily{lenses} & 1 & \citealp{mcgrath2023hydraeffectemergentselfrepair} \\
            & \methodfamily{steering directions} & -- & -- \\
        \midrule
        \multirow{3}{*}{Descriptions}
            & \methodfamily{unit labelling} & 8 & \citealp{bolukbasi2021interpretability, ramaswamy2023overlooked, kantamneni2025are, heap2026automated} \\
            & \methodfamily{activation verbalization} & -- & -- \\
            & \methodfamily{self explanations} & 6 & \citealp{lanham2023measuring, turpin2023language, ajwani2025llmgenerated, arcuschin2026chainofthought} \\
        \midrule
        \multirow{2}{*}{Unsupervised structure}
            & \methodfamily{sparse dictionaries} & 12 & \citealp{heindrich2025do, kantamneni2025are, li2026evaluating, meloux2026the, heap2026automated} \\
            & \methodfamily{geometry} & -- & -- \\
        \midrule
        \multirow{2}{*}{Summary statistics}
            & \methodfamily{performance benchmarking} & -- & -- \\
            & \methodfamily{internal statistics} & -- & -- \\
        \midrule
        \multirow{2}{*}{Example sets}
            & \methodfamily{counterfactual examples} & -- & -- \\
            & \methodfamily{example based} & -- & -- \\
        \midrule
        \multicolumn{2}{l}{Any method} & 6 & \citealp{meloux2026the} \\
        \bottomrule
    \end{tabularx}
    \caption{\textbf{Risk sources} by \mf{method family}: 67 findings from 27 sources. A finding can apply to several families. Missing values are when a \mf{method family} does not have a finding yet.}
    \label{tab:library_sources}
\end{table*}

%% file: latex/appendix/extended_analyses.tex
\section{Extended Analyses}
\label{app:extended_analyses}

\subsection{Validating Claim Extraction}
\label{app:extraction_validation}

Haiku, Sonnet and Opus each extract the claims of the 100 papers, and each then judges the three lists of every paper. For each extracted claim, a judge labels whether the paper makes it (\textit{yes}, \textit{partly} or \textit{no}); for each list, it lists the claims that are missing. Table~\ref{tab:annotator_analysis} reports, averaged over papers, \emph{precision}, the share of extracted claims labelled \textit{yes}, and \emph{coverage}, $\frac{\textit{yes}+\textit{partly}}{\textit{yes}+\textit{partly}+\textit{missing}}$. Agreement between the judges is the intraclass correlation ICC(2,1) (two-way random effects, absolute agreement, single rater) of the precision and coverage they give each list, and Gwet's AC1 of their labels for each claim. Haiku refused two papers. Because our field analysis focuses on high-priority controls, Table~\ref{tab:annotator_analysis_high_priority} additionally reports precision restricted to each extractor's high-priority empirical claims (coverage is omitted because missed claims carry no priority labels).

\begin{table*}
    \centering
    \small
    \begin{tabular}{lc ccc ccc}
        \toprule
        & & \multicolumn{3}{c}{Precision (\%)} & \multicolumn{3}{c}{Coverage (\%)} \\
        \cmidrule(lr){3-5} \cmidrule(lr){6-8}
        Extractor & Claims & Haiku & Sonnet & Opus & Haiku & Sonnet & Opus \\
        \midrule
        Haiku  & 26.8 & 91.6{\scriptsize$\pm$1.4} & 84.0{\scriptsize$\pm$2.3} & 85.2{\scriptsize$\pm$2.1} & 75.7{\scriptsize$\pm$1.6} & 77.1{\scriptsize$\pm$2.3} & 72.3{\scriptsize$\pm$1.7} \\
        Sonnet & 27.8 & 90.7{\scriptsize$\pm$1.8} & 87.8{\scriptsize$\pm$2.2} & 84.1{\scriptsize$\pm$2.8} & 75.8{\scriptsize$\pm$2.9} & 82.6{\scriptsize$\pm$2.0} & 74.4{\scriptsize$\pm$3.2} \\
        Opus   & 31.8 & 95.5{\scriptsize$\pm$0.7} & 91.7{\scriptsize$\pm$1.1} & 93.6{\scriptsize$\pm$1.1} & 88.4{\scriptsize$\pm$1.2} & 89.1{\scriptsize$\pm$1.4} & 88.6{\scriptsize$\pm$1.1} \\
        \midrule
        ICC(2,1) & & \multicolumn{3}{c}{0.47} & \multicolumn{3}{c}{0.72} \\
        AC1 (per claim) & & \multicolumn{3}{c}{0.89} & \multicolumn{3}{c}{--} \\
        \bottomrule
    \end{tabular}
    \caption{Claim extraction precision and coverage across 100 papers, with Haiku, Sonnet, and Opus acting as both extractors (rows) and judges (columns). Values are per-paper means ($\pm$ half the 95\% confidence interval), alongside mean extracted claims per paper and inter-judge agreement via ICC(2,1) (across 294 claim lists) and Gwet's AC1 (across 8{,}587 claims).}
    \label{tab:annotator_analysis}
\end{table*}

\begin{table}
    \centering
    \small
    \setlength{\tabcolsep}{3.5pt}
    \begin{tabular}{lc ccc}
        \toprule
        & & \multicolumn{3}{c}{Precision (\%)} \\
        \cmidrule(lr){3-5}
        Extractor & Claims & Haiku & Sonnet & Opus \\
        \midrule
        Haiku  & 3.7 & 92.9{\scriptsize$\pm$2.8} & 87.7{\scriptsize$\pm$3.6} & 89.5{\scriptsize$\pm$3.4} \\
        Sonnet & 5.3 & 94.3{\scriptsize$\pm$2.7} & 89.0{\scriptsize$\pm$3.6} & 87.9{\scriptsize$\pm$4.2} \\
        Opus   & 5.7 & 96.2{\scriptsize$\pm$2.0} & 93.9{\scriptsize$\pm$2.3} & 94.7{\scriptsize$\pm$2.2} \\
        \midrule
        ICC(2,1) & & \multicolumn{3}{c}{0.34} \\
        AC1 (per claim) & & \multicolumn{3}{c}{0.91} \\
        \bottomrule
    \end{tabular}
    \caption{Claim extraction precision across 100 papers restricted to each extractor's high-priority empirical claims (central to a headline generalized claim, or headline if supporting none), with Haiku, Sonnet, and Opus acting as both extractors (rows) and judges (columns). Values are per-paper means ($\pm$ half the 95\% confidence interval; 1 of Haiku's 98 extracted papers has no high-priority empirical claims and is omitted from its precision means), alongside mean high-priority claims per paper and inter-judge agreement via ICC(2,1) (across 293 lists) and Gwet's AC1 (across 1{,}440 claims).}
    \label{tab:annotator_analysis_high_priority}
\end{table}

\subsection{Validating Judging}
\label{app:judging_validation}

We draw 100 claims uniformly at random from the 1{,}582 empirical claims the corpus run judged on these papers (61 papers are drawn). Haiku, Sonnet and Opus each judge (as in step 3 in Figure~\ref{fig:agent_pipeline}) the same 100 claims (with the same candidate risks, findings and instructions), giving 796 assessments (a claim and a candidate risk) from each model, on three attributes:
\begin{compactitem}
    \item \textbf{Applies}: whether the \rk{risk} applies to the claim (any status but \emph{not applicable}); agreement is Gwet's AC1.
    \item \textbf{\cl{Control}}: how well the paper controls for the risk, on the scale \emph{unaddressed} $<$ \emph{partially addressed} $<$ \emph{addressed}, over the assessments every compared model says apply; agreement is ICC(2,1).
    \item \textbf{Severity}: the scale \emph{none} $<$ \emph{low} $<$ \emph{medium} $<$ \emph{high}, over all assessments; agreement is ICC(2,1).
\end{compactitem}
Table~\ref{tab:judge_agreement} reports these agreement scores alongside exact agreement (share of assessments with identical ratings) and, for the ordinal \emph{Control} and \emph{Severity} scales, agreement within one step.

\begin{table}
    \centering
    \small
    \setlength{\tabcolsep}{4pt}
    \begin{tabular}{ll cccc}
        \toprule
        & & All & H--S & H--O & S--O \\
        \midrule
        \multirow{2}{*}{Applies} & AC1 & 0.63 & 0.67 & 0.59 & 0.63 \\
         & Same (\%) & 67 & 80 & 77 & 78 \\
        \midrule
        \multirow{3}{*}{Control} & ICC(2,1) & 0.50 & 0.59 & 0.50 & 0.46 \\
         & Same (\%) & 57 & 73 & 70 & 63 \\
         & $\le$1 step (\%) & 99 & 100 & 100 & 99 \\
        \midrule
        \multirow{3}{*}{Severity} & ICC(2,1) & 0.69 & 0.71 & 0.65 & 0.71 \\
         & Same (\%) & 45 & 62 & 58 & 63 \\
         & $\le$1 step (\%) & 90 & 96 & 93 & 96 \\
        \bottomrule
    \end{tabular}
    \caption{Inter-model judging agreement (Step 3) between Haiku (H), Sonnet (S), and Opus (O) across 100 random empirical claims (796 claim--\rk{risk} assessments), reported overall (All) and pairwise. \emph{\cl{Control}} agreement is computed over assessments where the compared models agree the \rk{risk} applies ($n = 396$, $481$, $413$, and $460$, respectively).}
    \label{tab:judge_agreement}
\end{table}

\subsection{Cost}
\label{app:cost}

Each model runs the full \agentname pipeline (extraction, judging, and reporting) on 6 papers sampled at random from the 98 accepted by all models, using 8 parallel calls. Table~\ref{tab:cost} reports the mean cost per paper (at Claude Code CLI list prices) and wall-clock runtime.

\begin{table}
    \centering
    \footnotesize
    \setlength{\tabcolsep}{2.4pt}
    \begin{tabular}{l cc cccc c}
        \toprule
        & & & \multicolumn{4}{c}{Cost (\$)} & \\
        \cmidrule(lr){4-7}
        Model & Claims & Judged & Extr. & Judge & Report & Total & Min. \\
        \midrule
        Haiku  & 26.0 & 14.7 & 0.02 & 0.13 & 0.02 & 0.17 & 4.9 \\
        Sonnet & 14.3 & 7.7 & 0.19 & 0.94 & 0.08 & 1.21 & 1.4 \\
        Opus   & 26.8 & 14.5 & 0.48 & 3.67 & 0.33 & 4.49 & 3.8 \\
        \bottomrule
    \end{tabular}
    \caption{Mean per-paper extracted and judged claim counts, API cost (USD) by stage, and wall-clock runtime (minutes) for full \agentname runs across 6 random papers.}
    \label{tab:cost}
\end{table}

\subsection{Field Analysis}
\label{app:field_analysis}

\begin{table}[!t]
    \centering
    \tiny
    \begin{tabular}{lrrrr}
        \toprule
        & 2024 & 2025 & 2026 & All \\
        \midrule
        \multicolumn{5}{c}{\textbf{Papers selected / published}} \\
        \midrule
        ACL & 50 / 1{,}915 & 106 / 3{,}086 & 174 / 4{,}459 & 330 / 9{,}460 \\
        EMNLP & 61 / 2{,}271 & 129 / 3{,}214 & 309 / 5{,}182 & 499 / 10{,}667 \\
        NAACL & 16 / 858 & 43 / 1{,}193 & -- & 59 / 2{,}051 \\
        EACL & 17 / 381 & -- & 44 / 799 & 61 / 1{,}180 \\
        COLM & 20 / 299 & 36 / 418 & 105 / 856 & 161 / 1{,}573 \\
        ICLR & 39 / 2{,}260 & 103 / 3{,}703 & 191 / 5{,}351 & 333 / 11{,}314 \\
        ICML & 41 / 2{,}610 & 80 / 3{,}257 & 229 / 6{,}341 & 350 / 12{,}208 \\
        NeurIPS & 71 / 4{,}035 & 129 / 5{,}286 & -- & 200 / 9{,}321 \\
        \midrule
        All & 315 / 14{,}629 & 626 / 20{,}157 & 1{,}052 / 22{,}988 & 1{,}993 / 57{,}774 \\
        \midrule
        \multicolumn{5}{c}{\textbf{Claims extracted}} \\
        \midrule
        Empirical & 4{,}423 & 9{,}294 & 18{,}104 & 31{,}821 \\
        Generalized & 2{,}501 & 5{,}416 & 10{,}304 & 18{,}221 \\
        Theoretical & 328 & 635 & 1{,}166 & 2{,}129 \\
        \bottomrule
    \end{tabular}
    \caption{Audited corpus of interpretability papers (selected / published) by conference and year, alongside the number of extracted claims by kind. Dashes denote unheld conferences or unpublished proceedings.}
    \label{tab:corpus_analysis}
\end{table}

\begin{figure}
    \centering
    \includegraphics[width=\linewidth]{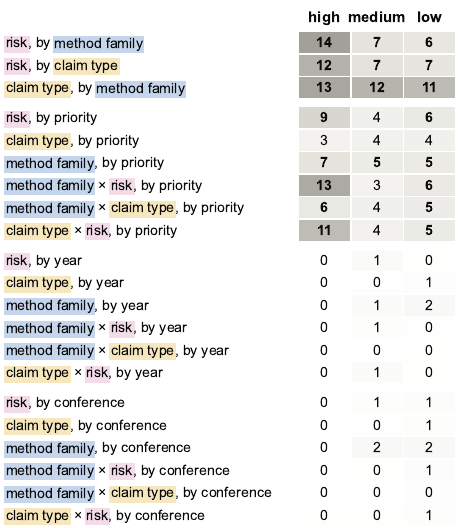}
    \caption{Shift in the distribution of potentially missing \cl{controls} across one attribute when conditioning on another (total variation distance on a 0--100 scale, above a shuffled baseline), shown by priority. Rows with $\times$ measure shifts within each value of the first attribute, and ``by priority'' compares that priority against the other two (values $\ge 5$ in bold; 0 indicates no difference beyond chance).}
    \label{fig:change_analysis}
\end{figure}

\paragraph{Attribute dependencies.} We examine how strongly the distribution of potentially missing controls across risks, claim types, and method families depends on other attributes (Figure~\ref{fig:change_analysis}). Method family, claim type, and risk depend on one another across all priority levels, and each shifts across priorities. In contrast, these distributions vary by at most 2 points across years and conferences, even within a given method family or claim type.

\begin{figure*}[p]
    \centering
    \includegraphics[width=\textwidth]{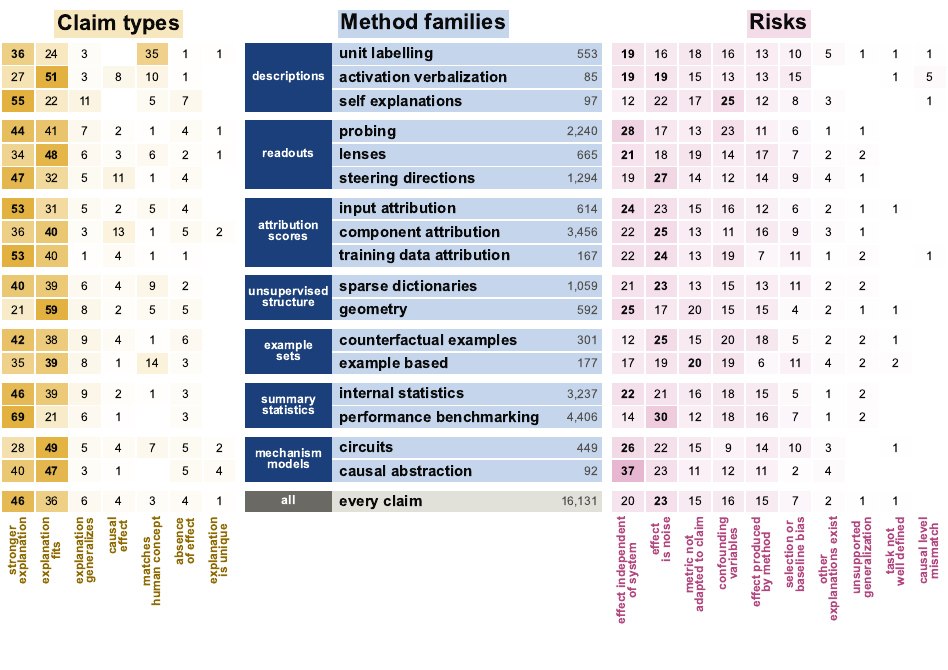}\\[6pt]
    \includegraphics[width=\textwidth]{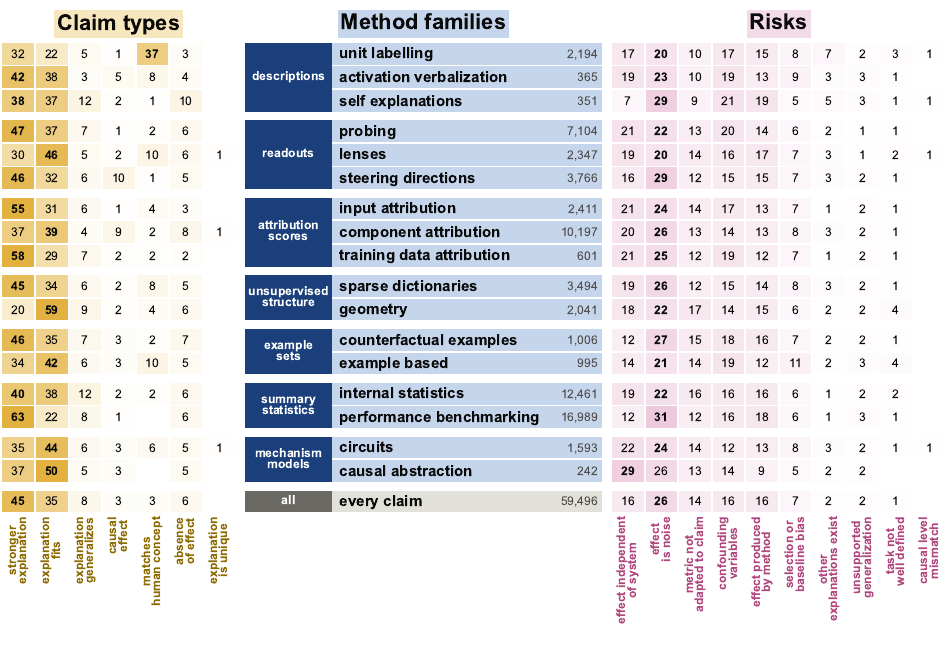}
    \caption{Distribution of potentially missing \cl{controls} at medium (top) and low (bottom) priority for each \mf{method family} across \ct{claim types} and \rk{risks} (in \%), following the format of Figure~\ref{fig:analysis_risk}.}
    \label{fig:priority_method_analysis}
\end{figure*}

\begin{figure*}
    \centering
    \includegraphics[width=\textwidth]{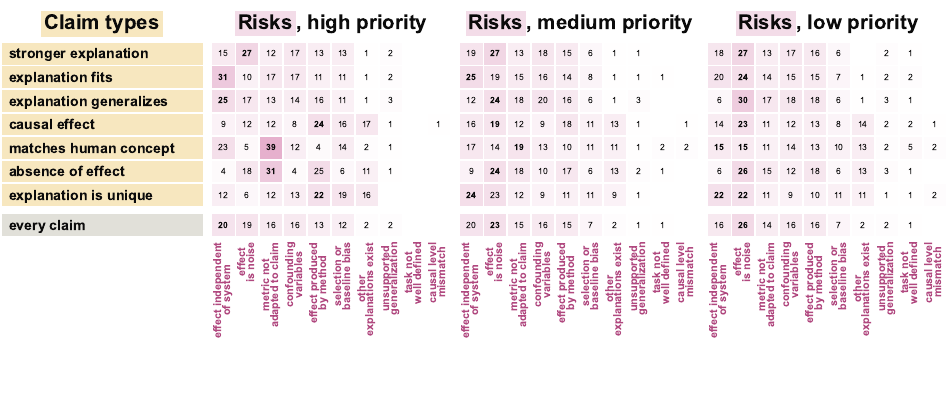}
    \caption{Distribution of potentially missing \cl{controls} for each \ct{claim type} across \rk{risks} (in \%) at high, medium, and low priority, with aggregates in the bottom row.}
    \label{fig:priority_claim_analysis}
\end{figure*}

\paragraph{Priority.} Figures~\ref{fig:priority_method_analysis} and~\ref{fig:priority_claim_analysis} break down potentially missing controls at medium and low priority. For most method families, these controls still fall mainly on \claimtype{stronger explanation} and \claimtype{explanation fits} claims. Across risks, however, distributions flatten at lower priorities: at low priority, \risk{effect is noise} becomes the leading risk for every method family except \methodfamily{causal abstraction}, and leads or ties for every claim type.

\begin{figure*}[p]
    \centering
    \includegraphics[width=\textwidth]{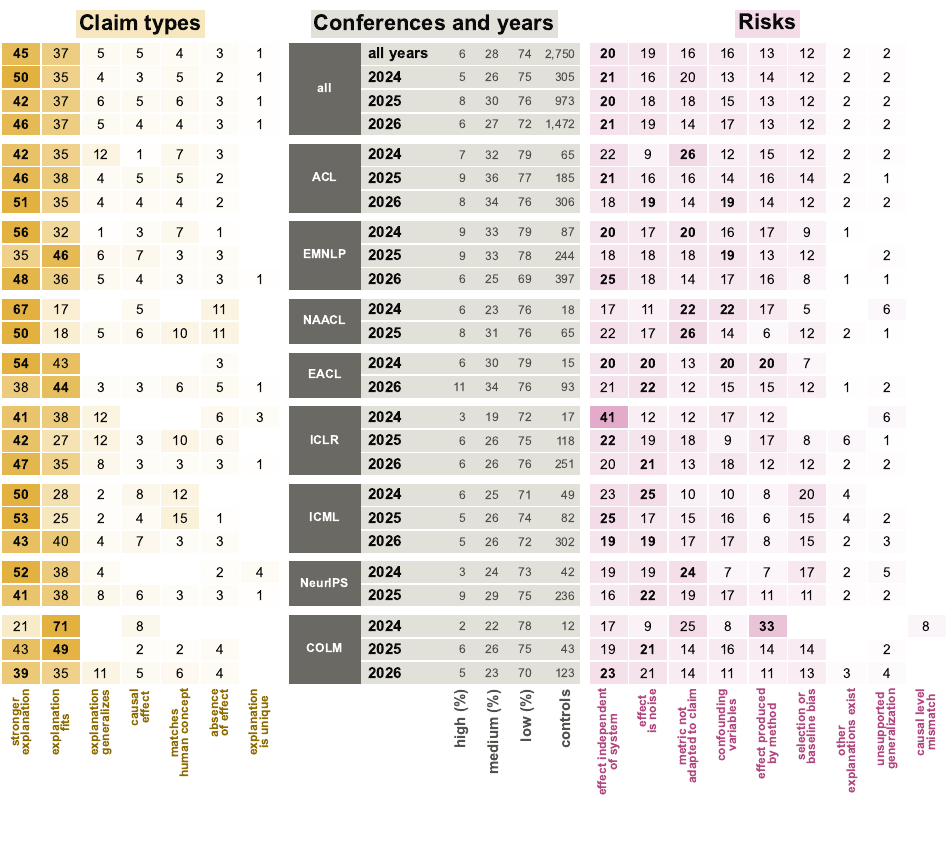}
    \caption{Distribution of potentially missing high-priority \cl{controls} by conference and year across \ct{claim types} and \rk{risks} (in \%). Centre columns report the share of empirical claims missing a control at each priority alongside total high-priority counts.}
    \label{fig:conference_year_analysis}
\end{figure*}

\begin{figure*}[p]
    \centering
    \includegraphics[width=\textwidth]{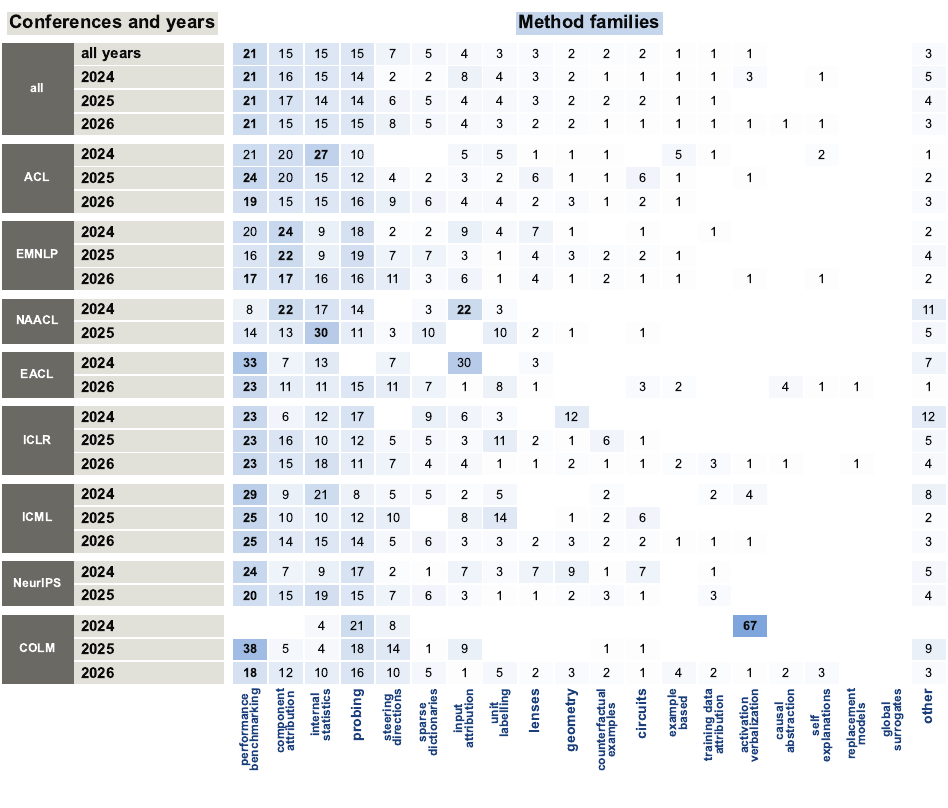}
    \caption{Distribution of potentially missing high-priority \cl{controls} by conference and year across \mf{method families} (in \%), using the rows of Figure~\ref{fig:conference_year_analysis}.}
    \label{fig:conference_year_families}
\end{figure*}

\begin{figure*}[p]
    \centering
    \includegraphics[width=\textwidth]{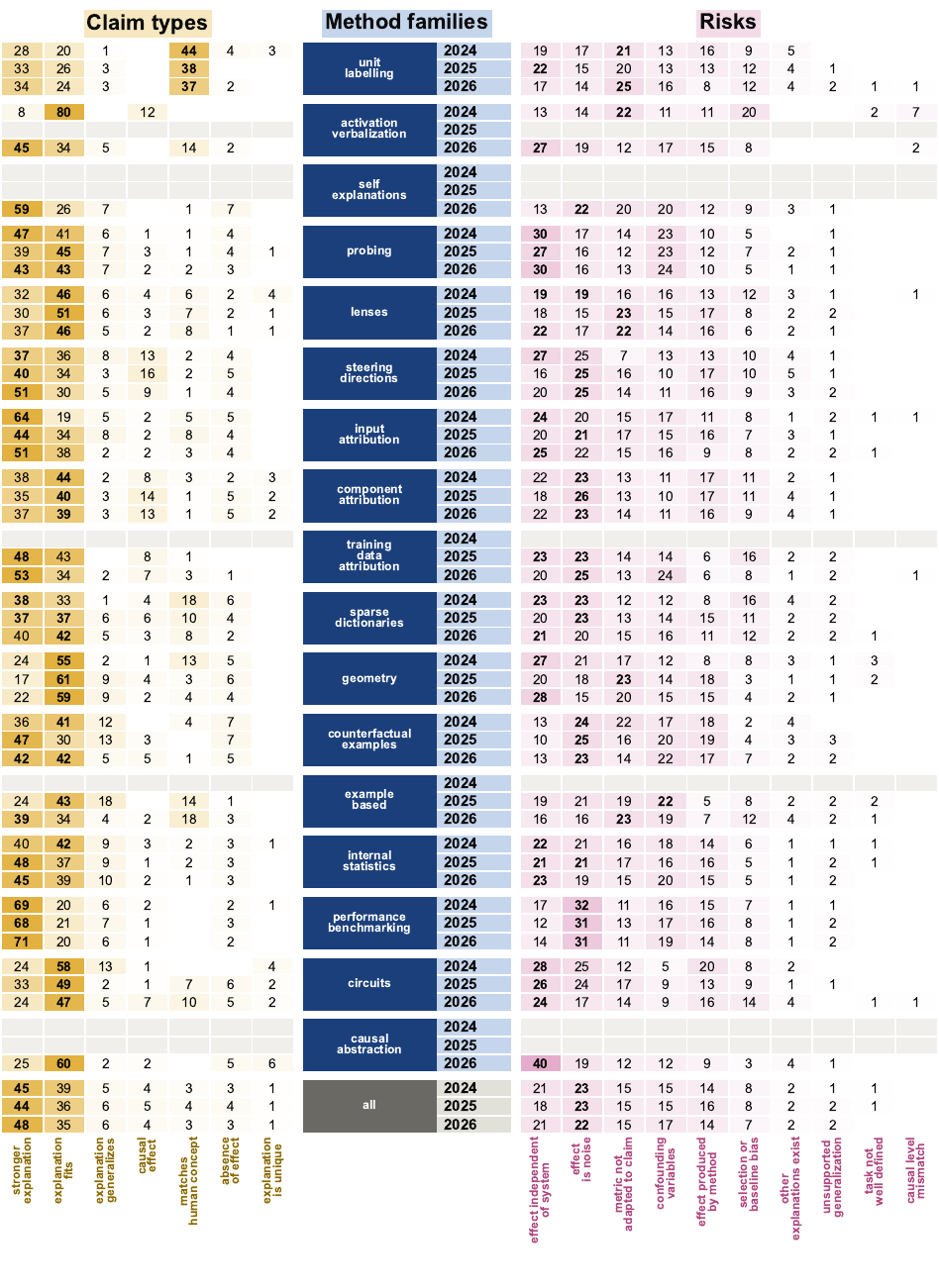}
    \caption{Distribution of combined high- and medium-priority potentially missing \cl{controls} for each \mf{method family} by year across \ct{claim types} and \rk{risks} (in \%), with aggregates in the bottom row. Year rows with fewer than 30 missing controls are shaded grey.}
    \label{fig:split_analysis}
\end{figure*}

\paragraph{Year and conference.} Figures~\ref{fig:conference_year_analysis} and~\ref{fig:conference_year_families} examine differences across conferences and years. The rate at which empirical claims potentially miss a control varies over time and venue: it peaks in 2025 at every priority, and at high and medium priority it is highest at ACL and EACL and lowest at COLM. However, the relative breakdown across claim types, risks, and method families changes little across years and conferences, even within individual method families (by year in Figure~\ref{fig:split_analysis}; by conference in Figure~\ref{fig:change_analysis}).

